\documentclass[twoside,11pt]{article}
\usepackage[T1]{fontenc}
\usepackage{lmodern}
\usepackage{array,booktabs,longtable,listings,xcolor,placeins,amsmath,microtype,tikz,pgfplots,xurl}
\usetikzlibrary{arrows.meta,positioning,calc}
\pgfplotsset{compat=1.18}
\usepackage[utf8]{inputenc}
\usepackage{epsfig}
\usepackage{amssymb}
\usepackage{natbib}
\usepackage{graphicx}
\usepackage[colorlinks=false,allbordercolors={1 1 1}]{hyperref}
\bibpunct{(}{)}{;}{a}{,}{,}

\makeatletter
\newif\if@preprint\@preprinttrue
 
\@twosidetrue \@mparswitchtrue \def\ds@draft{\overfullrule 5pt}

\def\@startsiction#1#2#3#4#5#6{\if@noskipsec \leavevmode \fi
   \par \@tempskipa #4\relax
   \@afterindenttrue
   \ifdim \@tempskipa <\z@ \@tempskipa -\@tempskipa \@afterindentfalse\fi
   \if@nobreak \everypar{}\else
     \addpenalty{\@secpenalty}\addvspace{\@tempskipa}\fi \@ifstar
     {\@ssect{#3}{#4}{#5}{#6}}{\@dblarg{\@sict{#1}{#2}{#3}{#4}{#5}{#6}}}}

\def\@sict#1#2#3#4#5#6[#7]#8{\ifnum #2>\c@secnumdepth
     \def\@svsec{}\else
     \refstepcounter{#1}\edef\@svsec{\csname the#1\endcsname}\fi
     \@tempskipa #5\relax
      \ifdim \@tempskipa>\z@
        \begingroup #6\relax
          \@hangfrom{\hskip #3\relax\@svsec\hskip 0.1em}
                    {\interlinepenalty \@M #8\par}
        \endgroup
       \csname #1mark\endcsname{#7}\addcontentsline
         {toc}{#1}{\ifnum #2>\c@secnumdepth \else
                      \protect\numberline{\csname the#1\endcsname}\fi
                    #7}\else
        \def\@svsechd{#6\hskip #3\@svsec #8\csname #1mark\endcsname
                      {#7}\addcontentsline
                           {toc}{#1}{\ifnum #2>\c@secnumdepth \else
                             \protect\numberline{\csname the#1\endcsname}\fi
                       #7}}\fi
     \@xsect{#5}}

\let\originalJMLRappendix\appendix
\renewcommand{\appendix}{
\originalJMLRappendix    
\def\@sict##1##2##3##4##5##6[##7]##8{\ifnum ##2>\c@secnumdepth
     \def\@svsec{}\else
     \refstepcounter{##1}\edef\@svsec{\csname the##1\endcsname}\fi
     \@tempskipa ##5\relax
      \ifdim \@tempskipa>\z@
        \begingroup ##6\relax
          \@hangfrom{\hskip ##3\relax Appendix \@svsec.\hskip 0.1em}
                    {\interlinepenalty \@M ##8\par}
        \endgroup
       \csname ##1mark\endcsname{##7}\addcontentsline
         {toc}{##1}{\ifnum ##2>\c@secnumdepth \else
                      \protect\numberline{\csname the##1\endcsname}\fi
                    ##7}\else
        \def\@svsechd{##6\hskip ##3\@svsec ##8\csname ##1mark\endcsname
                      {##7}\addcontentsline
                           {toc}{##1}{\ifnum ##2>\c@secnumdepth \else
                             \protect\numberline{\csname the##1\endcsname}\fi
                       ##7}}\fi
     \@xsect{##5}}
}

\def\@sect#1#2#3#4#5#6[#7]#8{\ifnum #2>\c@secnumdepth
     \def\@svsec{}\else 
     \refstepcounter{#1}\edef\@svsec{\csname the#1\endcsname\hskip 0.5em }\fi
     \@tempskipa #5\relax
      \ifdim \@tempskipa>\z@ 
        \begingroup #6\relax
          \@hangfrom{\hskip #3\relax\@svsec}{\interlinepenalty \@M #8\par}
        \endgroup
       \csname #1mark\endcsname{#7}\addcontentsline
         {toc}{#1}{\ifnum #2>\c@secnumdepth \else
                      \protect\numberline{\csname the#1\endcsname}\fi
                    #7}\else
        \def\@svsechd{#6\hskip #3\@svsec #8\csname #1mark\endcsname
                      {#7}\addcontentsline
                           {toc}{#1}{\ifnum #2>\c@secnumdepth \else
                             \protect\numberline{\csname the#1\endcsname}\fi
                       #7}}\fi
     \@xsect{#5}}

\def\section{\@startsiction{section}{1}{\z@}{-0.24in}{0.10in}
             {\large\bf\raggedright}}
\def\subsection{\@startsection{subsection}{2}{\z@}{-0.20in}{0.08in}
                {\normalsize\bf\raggedright}}
\def\subsubsection{\@startsection{subsubsection}{3}{\z@}{-0.18in}{0.08in}
                {\normalsize\sc\raggedright}}
\def\paragraph{\@startsiction{paragraph}{4}{\z@}{1.5ex plus
  0.5ex minus .2ex}{-1em}{\normalsize\bf}}
\def\subparagraph{\@startsiction{subparagraph}{5}{\z@}{1.5ex plus
  0.5ex minus .2ex}{-1em}{\normalsize\bf}}

\long\def\@makefntext#1{\@setpar{\@@par\@tempdima \hsize 
             \advance\@tempdima-15pt\parshape \@ne 15pt \@tempdima}\par
             \parindent 2em\noindent \hbox to \z@{\hss{\@thefnmark}. \hfil}#1}

\renewenvironment{abstract}
{\centerline{\large\bf Abstract}\vspace{0.7ex}%
  \bgroup\leftskip 20pt\rightskip 20pt\small\noindent\ignorespaces}%
{\par\egroup\vskip 0.25ex}

{\par\egroup\vskip 0.25ex}

\newlength\aftertitskip     \newlength\beforetitskip
\newlength\interauthorskip  \newlength\aftermaketitskip

\def\maketitle{\par
 \begingroup
   \def\thefootnote{\fnsymbol{footnote}}
   \def\@makefnmark{\hbox to 0pt{$^{\@thefnmark}$\hss}}
   \@maketitle \@thanks
 \endgroup
\setcounter{footnote}{0}
 \let\maketitle\relax \let\@maketitle\relax
 \gdef\@thanks{}\gdef\@author{}\gdef\@title{}\let\thanks\relax}

\def\@startauthor{\noindent \normalsize\bf}
\def\@endauthor{}
\def\@starteditor{\noindent \small {\bf Editor:~}}
\def\@endeditor{\normalsize}
\def\@maketitle{\vbox{\hsize\textwidth
 \linewidth\hsize \vskip \beforetitskip
 {\begin{center} \Large\bf \@title \par \end{center}} \vskip \aftertitskip
 {\def\and{\unskip\enspace{\rm and}\enspace}%
  \def\addr{\small\it}%
  \def\email{\hfill\small\sc}%
  \def\name{\normalsize\bf}%
  \def\AND{\@endauthor\rm\hss \vskip \interauthorskip \@startauthor}
  \@startauthor \@author \@endauthor}
  \vskip \aftermaketitskip
  \if@preprint
  \else
  \noindent \@starteditor \@editor \@endeditor
  \vskip \aftermaketitskip
  \fi
}}

\def\editor#1{\gdef\@editor{#1}}

\def\jmlrheading#1#2#3#4#5#6#7{\def\ps@jmlrtps{\let\@mkboth\@gobbletwo%
\if@preprint
\def\@oddhead{} 
\def\@oddfoot{\parbox[t]{\textwidth}{\raggedright \scriptsize \copyright #2 #7.\\[5pt] 
License: CC-BY 4.0, see \url{https://creativecommons.org/licenses/by/4.0/}.\hfill}}%
\else
\def\@oddhead{\scriptsize Journal of Machine Learning Research #1 (#2) #3 \hfill Submitted #4; Published #5}%
\def\@oddfoot{\parbox[t]{\textwidth}{\raggedright \scriptsize \copyright #2 #7.\\[5pt] 
License: CC-BY 4.0, see \url{https://creativecommons.org/licenses/by/4.0/}. Attribution requirements
are provided at \url{http://jmlr.org/papers/v#1/#6.html}.\hfill}}%
\fi

\def\@evenhead{}\def\@evenfoot{}}%
\thispagestyle{jmlrtps}}

\def\ShortHeadings#1#2{\def\ps@jmlrps{\let\@mkboth\@gobbletwo%
\def\@oddhead{\hfill {\small\sc #1} \hfill}%
\def\@oddfoot{\hfill \small\rm \thepage \hfill}%
\def\@evenhead{\hfill {\small\sc #2} \hfill}%
\def\@evenfoot{\hfill \small\rm \thepage \hfill}}%
\pagestyle{jmlrps}}

\def\figurecaption#1#2{\noindent\hangindent 40pt
                       \hbox to 36pt {\small\sl #1 \hfil}
                       \ignorespaces {\small #2}}

\long\def\@makecaption#1#2{
   \vskip 10pt 
   \setbox\@tempboxa\hbox{#1: #2}
   \ifdim \wd\@tempboxa >\hsize               
       \begin{list}{#1:}{
       \settowidth{\labelwidth}{#1:}
       \setlength{\leftmargin}{\labelwidth}
       \addtolength{\leftmargin}{\labelsep}
        }\item #2 \end{list}\par   
     \else                                    
       \hbox to\hsize{\hfil\box\@tempboxa\hfil}  
   \fi}

\newcommand{\BlackBox}{\rule{1.5ex}{1.5ex}}  
\ifdefined\proof
    \renewenvironment{proof}{\par\noindent{\bf Proof\ }}{\hfill\BlackBox\\[2mm]}
\else
    \newenvironment{proof}{\par\noindent{\bf Proof\ }}{\hfill\BlackBox\\[2mm]}
\fi

\makeatother

\hypersetup{hidelinks,pdftitle={Notes to Self: Dissecting Self-Written Memory in Language Model Planning},pdfauthor={Arya Akhavan; Diego Gomez; David Janz; Patrick Rebeschini; Csaba Szepesvári}}
\usepackage{float}
\begin{document}
\raggedbottom
\begin{center}
{\Large\bfseries Notes to self: Dissecting self-written memory\\[3pt]
in language model planning\par}
\vspace{0.9em}
{\normalsize\bfseries
Arya Akhavan\textsuperscript{1}\quad
Diego Gomez\textsuperscript{2}\quad
David Janz\textsuperscript{1}\\[4pt]
Patrick Rebeschini\textsuperscript{1}\quad
Csaba Szepesvári\textsuperscript{2}\par}
\vspace{0.5em}
{\small
\textsuperscript{1}University of Oxford\qquad
\textsuperscript{2}University of Alberta}
\end{center}
\begin{abstract}
Deployed language models keep their weights fixed, and practical efforts to improve them across sequential tasks usually rely on hand-crafted memory harnesses or user-edited notes. A simpler aspiration is to let the model maintain its own notes freely between calls, testing the model's own capacity to improve rather than the harness designer's cleverness. Showing that self-written notes beat empty memory, however, conflates the prompt to write notes, carrying state across tasks, and benefiting from problem attempts beyond advice the model could write upfront from the rules alone. We separate these effects in one-shot Sokoban planning (GPT-5.6-sol, low reasoning, fresh conversations, no correctness feedback) via three controls: write-and-discard, replicated rules-only guides evaluated frozen, and matched continued updating from a shared guide. First, keeping notes consistently lifts solve rates by 10--14 percentage points over write-and-discard (to 88--90\%), mainly by halving illegal plans. Second, experience attribution hinges on the static baseline: requesting concise rules-only advice shrinks a 23-point frozen-board gap to an unresolved 1.9 points (83.3\% versus 81.5\%). Third, revising a concise guide yields an uncertain overall change (+1.1 points), yet splits across difficulty: fixed guidance leads early before falling to 70.7\% on the hardest puzzles, while guided updating immediately collapses the 5,000-character guide to roughly 750 characters on the first puzzle and holds 84--91\% alongside empty-start updating. Self-written memory delivers a real feedback-free boost, yet separating persistence, upfront preparation, and revision is essential to tell what experience actually adds.
\end{abstract}
\section{Introduction}
Deployed language models typically keep their trained weights fixed. In practice, systems that try to improve across sequential tasks usually rely on hand-crafted memory harnesses, retrieval pipelines, or notes edited by a user. A simpler and more appealing aspiration is to let the model manage its own unstructured notes freely from one call to the next: doing so removes one more layer for users and engineers to hand-tune, and tests the model's own capacity to improve ``on the job'' rather than the harness designer's cleverness. Humans working through a curriculum of hard planning puzzles naturally distill reusable lessons (ordering rules, bottleneck patterns, and reminders about costly mistakes) that make later boards tractable. We ask whether a frozen language model can do something similar by writing and editing its own external memory bank across sequential puzzles, and whether notes shaped by attempting puzzles actually outperform advice the model can prepare upfront from the rules alone.

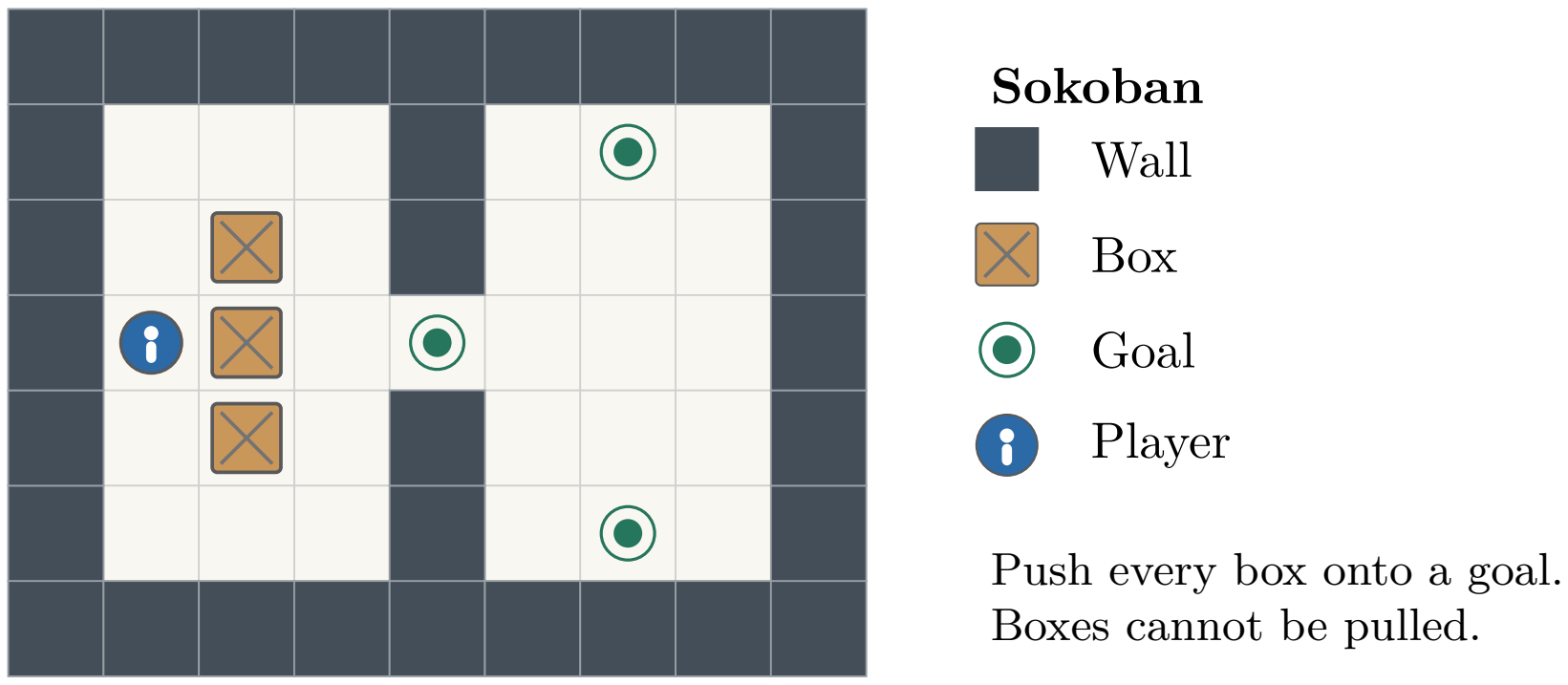
\begin{figure}[!htb]
\centering
\begin{tikzpicture}[x=.66cm,y=.66cm,font=\small]
  \definecolor{sokofloor}{RGB}{249,247,241}
  \definecolor{sokowall}{RGB}{67,78,89}
  \definecolor{sokobox}{RGB}{202,151,91}
  \definecolor{sokogoal}{RGB}{38,117,93}
  \definecolor{sokoplayer}{RGB}{43,106,167}
  \fill[sokofloor] (0,0) rectangle (9,7);
  \foreach \x in {0,...,8} {
    \foreach \y in {0,...,6} {
      \draw[black!18,line width=.3pt] (\x,\y) rectangle ++(1,1);
    }
  }
  \foreach \x in {0,...,8} {
    \filldraw[fill=sokowall,draw=white!45!sokowall,line width=.35pt] (\x,0) rectangle ++(1,1);
    \filldraw[fill=sokowall,draw=white!45!sokowall,line width=.35pt] (\x,6) rectangle ++(1,1);
  }
  \foreach \y in {1,...,5} {
    \filldraw[fill=sokowall,draw=white!45!sokowall,line width=.35pt] (0,\y) rectangle ++(1,1);
    \filldraw[fill=sokowall,draw=white!45!sokowall,line width=.35pt] (8,\y) rectangle ++(1,1);
  }
  \foreach \y in {1,2,4,5} {
    \filldraw[fill=sokowall,draw=white!45!sokowall,line width=.35pt] (4,\y) rectangle ++(1,1);
  }
  \foreach \x/\y in {4/3,6/1,6/5} {
    \fill[sokogoal] (\x+.5,\y+.5) circle[radius=.15];
    \draw[sokogoal,line width=.6pt] (\x+.5,\y+.5) circle[radius=.28];
  }
  \foreach \y in {2,3,4} {
    \filldraw[fill=sokobox,draw=black!65,line width=.7pt,rounded corners=1pt] (2.14,\y+.14) rectangle (2.86,\y+.86);
    \draw[black!55,line width=.7pt] (2.23,\y+.23) -- (2.77,\y+.77) (2.23,\y+.77) -- (2.77,\y+.23);
  }
  \filldraw[fill=sokoplayer,draw=black!65,line width=.6pt] (1.5,3.5) circle[radius=.32];
  \fill[white] (1.5,3.60) circle[radius=.075];
  \draw[white,line width=2pt,line cap=round] (1.5,3.46) -- (1.5,3.34);
  \node[anchor=west,font=\small\bfseries] at (10.1,6.2) {Sokoban};
  \filldraw[fill=sokowall,draw=sokowall] (10.15,5.1) rectangle ++(.65,.65);
  \node[anchor=west] at (11.15,5.425) {Wall};
  \filldraw[fill=sokobox,draw=black!65,rounded corners=1pt] (10.15,4.1) rectangle ++(.65,.65);
  \draw[black!55,line width=.7pt] (10.24,4.19) -- (10.71,4.66) (10.24,4.66) -- (10.71,4.19);
  \node[anchor=west] at (11.15,4.425) {Box};
  \fill[sokogoal] (10.475,3.425) circle[radius=.15];
  \draw[sokogoal,line width=.6pt] (10.475,3.425) circle[radius=.28];
  \node[anchor=west] at (11.15,3.425) {Goal};
  \filldraw[fill=sokoplayer,draw=black!65] (10.475,2.425) circle[radius=.32];
  \fill[white] (10.475,2.525) circle[radius=.075];
  \draw[white,line width=2pt,line cap=round] (10.475,2.385) -- (10.475,2.265);
  \node[anchor=west] at (11.15,2.425) {Player};
  \node[anchor=north west,align=left,text width=4.0cm,font=\footnotesize] at (10.1,1.5) {Push every box onto a goal.\\Boxes cannot be pulled.};
\end{tikzpicture}
\caption{An illustrative Sokoban board. The central goal is also the only passage between the two rooms. Two boxes must pass through it to reach the goals on the right; only then can a box remain on the central goal. The reminder to keep the passage open therefore guides decisions about several boxes. This board illustrates the rules and is not part of the reported evaluations.}
\label{fig:sokoban-board}
\end{figure}

Our testbed is Sokoban, a grid puzzle in which a player pushes boxes onto marked goals without being able to pull them. Even a single legal push can render a board unsolvable. We chose Sokoban for three reasons. First, its rules are fixed and explicit, yet planning is computationally hard (PSPACE-complete), so a computationally bounded solver stands to gain from compact, reusable heuristics across boards even though every board requires a different move sequence (Figure~\ref{fig:sokoban-board}). Second, any proposed plan can be verified exactly offline, giving an unambiguous measure of success and failure modes. Third, because the rules are concise and shared across all boards, we can directly compare notes accumulated during puzzle attempts against advice written beforehand from the rules alone.

In our protocol, the model attempts puzzles sequentially in fresh conversations, returning both a complete push plan and a replacement memory bank in a single response. The memory bank is the only information carried across attempts. We intentionally withhold external correctness feedback: the offline verifier checks every plan, but the model never sees grades, legality errors, or reference solutions, and no weights are updated. This isolates the strictest deployment regime, common in practice and in prior test-time memory work \citep{suzgun2026dynamic}, where no automated verifier exists at test time. Any improvement must come from what the model notices while attempting boards and how it organises that advice for its future self. Extending the same controls to verifier-feedback regimes is a natural next step we return to in Section~\ref{sec:discussion}.

\paragraph{Why three separate comparisons?}
Seeing solve rates jump when a model keeps notes is not enough to show that earlier puzzle attempts drove the gain. A naive comparison against an unprompted baseline mixes together three distinct effects: the nudge of being asked to write notes, the benefit of carrying notes across tasks, and extracting advice from problem attempts beyond what the model could write upfront from the rules alone. We use three controlled comparisons to separate them.

First, \textbf{does keeping notes help beyond writing them?} Both conditions receive the same prompt asking for a plan and persistent notes; one retains the notes for the next puzzle, while the \emph{write-and-discard} control silently resets the bank to empty. Comparing both against a solution-only baseline separates the effect of the writing prompt from the effect of state persistence.

Second, \textbf{does attempting puzzles produce better advice than reading the rules once?} We ask the model to draft a \emph{rules-only guide} directly from the Sokoban rules, without seeing any boards, attempts, or saved notes. We then freeze both the notes accumulated across puzzle attempts (\emph{experience banks}) and the rules-only guides and evaluate every text on the same fresh boards, replicating both preparation procedures independently to measure variation across generated texts. Crucially, we test both standard rules-only preparation and a \emph{concise} variant that adds a single soft length target.

Third, \textbf{once a strong static guide is available, does continuing to revise it help?} In a matched $2\times 2$ design, each puzzle sequence begins either empty or with a shared concise rules-only guide, and either keeps the initial state fixed or retains valid revisions across 75 puzzles spanning five escalating difficulty tiers (from three-box to extreme five-box boards). This tests whether online revision adds value beyond a good starting guide, and whether its effect changes as puzzles grow harder.

\paragraph{Summary of findings.}
\begin{itemize}
\item \textbf{Persistence gives a robust, feedback-free boost.} Across six independent 75-puzzle histories, retaining notes solved 88.0\% of puzzles versus 78.0\% for write-and-discard (+10.0 percentage points, positive in every history) and 72.4\% for solution-only solving. Merely requiring notes without keeping them already accounted for 5.6 points of the naive 15.6-point jump. A separate five-history study independently replicated the retention gain at 89.9\% versus 76.3\% (+13.6 points; positive in four histories and tied in one). Across all eleven histories in both studies, persistence won ten times and tied once, cutting illegal plans by more than half.
\item \textbf{Static baseline design dramatically alters attribution.} On 45 fresh boards, four experience banks outperformed four standard rules-only guides by 23.3 points (92.2\% versus 68.9\%). Adding one sentence asking for concise rules-only advice raised rules-only performance to 89.4\%, shrinking the gap to 2.8 points, while two archived standard guides scored 90.0\% on the same boards. In a larger 72-board replication comparing six new experience banks against twelve new concise guides, solve rates were 83.3\% versus 81.5\% (+1.85 points, 95\% crossed-bootstrap interval $[-4.28, 7.87]$), leaving any advantage of experience-based preparation unresolved.
\item \textbf{Updating interacts strongly with starting guidance and shows a difficulty split.} Across five matched 75-puzzle histories, updating an initial concise guide averaged 86.9\% versus 85.9\% fixed (+1.07 points, 95\% interval $[-9.10, 11.23]$), with a smaller updating gain than starting empty in every matched history (interaction $-12.53$ points). Yet the aggregate hides a striking pattern across difficulty tiers: fixed concise guidance led on the first three tiers (91.1\% versus 85.8\% for evolving guidance and 90.2\% for empty-start updating) before falling to 70.7\% on the hardest (extreme) tier, where empty-start updating stayed at 90.7\% and evolving guidance reached 84.0\% after collapsing the initial 5,000-character guide to 535--947 characters on the very first puzzle in all five histories.
\end{itemize}

Together, these results show that using a frozen language model as an on-the-job learner via self-written notes is subtler than either the optimistic claim of large experience gains or the dismissal that notes are merely static prompting. Appendix~\ref{app:warm} also records a supporting study on warm-starting new Sokoban histories from saved checkpoints. Section~\ref{sec:related} situates our controls alongside Reflexion, Dynamic Cheatsheet, ReasoningBank, Agentic Context Engineering, TextCraft, and recent work on faulty memory updates \citep{shinn2023reflexion,suzgun2026dynamic,ouyang2026reasoningbank,zhang2026ace,artiles2026textcraft,zhang2026faulty}.

\section{Experimental design}
\label{sec:study-design}
\begin{figure}[!htb]
\centering
\begin{tikzpicture}[>=Latex,font=\small,
 box/.style={draw=black!65,rounded corners=2pt,align=center,text width=3.55cm,minimum height=.95cm,inner sep=5pt},
 every path/.style={line width=.65pt}]
\node[anchor=west,font=\small\bfseries] at (-1.95,.85) {(a) Retention: the same writing task, different persistence};
\node[box] (a1) at (0,0) {Attempt a puzzle\\and write notes};
\node[box] (a2) at (4.8,0) {Keep the notes};
\node[box] (a3) at (9.6,0) {Next puzzle\\with previous notes};
\draw[->] (a1) -- (a2); \draw[->] (a2) -- (a3);
\node[box] (d1) at (0,-1.3) {Attempt the same puzzle\\and write notes};
\node[box] (d2) at (4.8,-1.3) {Discard the notes};
\node[box] (d3) at (9.6,-1.3) {Next puzzle\\with an empty bank};
\draw[->] (d1) -- (d2); \draw[->] (d2) -- (d3);
\node[anchor=west,font=\small\bfseries] at (-1.95,-2.35) {(b) Preparation: different sources, the same frozen evaluation};
\node[box] (e) at (0,-3.25) {Attempt 75 puzzles\\and revise notes};
\node[box] (r) at (9.6,-3.25) {Read the rules\\and write a guide once};
\node[box,text width=10.4cm] (eval) at (4.8,-4.7) {Hold each completed text fixed on the same fresh puzzles.\\Discard all proposed updates during evaluation.};
\draw[->] (e.south) -- (eval.north -| e.south);
\draw[->] (r.south) -- (eval.north -| r.south);
\node[anchor=west,font=\small\bfseries] at (-1.95,-5.8) {(c) Continued updating: the same starting guide, different revision policies};
\node[box] (g) at (0,-7.15) {Start with the same\\rules-only guide};
\node[box,text width=7.7cm] (fixed) at (7.5,-6.5) {Attempt successive puzzles; restore the initial guide each time};
\node[box,text width=7.7cm] (update) at (7.5,-7.85) {Attempt the same puzzles; carry each valid revision forward};
\draw[->] (g.east) -- ++(.6,0) |- (fixed.west);
\draw[->] (g.east) -- ++(.6,0) |- (update.west);
\end{tikzpicture}
\caption{Three controls separate retention, preparation, and continued updating. Every attempt starts in a fresh conversation and returns a plan and proposed replacement notes; verification results never reach the model. In (a), both conditions start empty. In (b), each text is frozen before evaluation; the 45-board study also includes an empty control. In (c), each history uses one shared initial guide, alongside matched empty-start fixed and updating arms.}
\label{fig:protocol}
\end{figure}
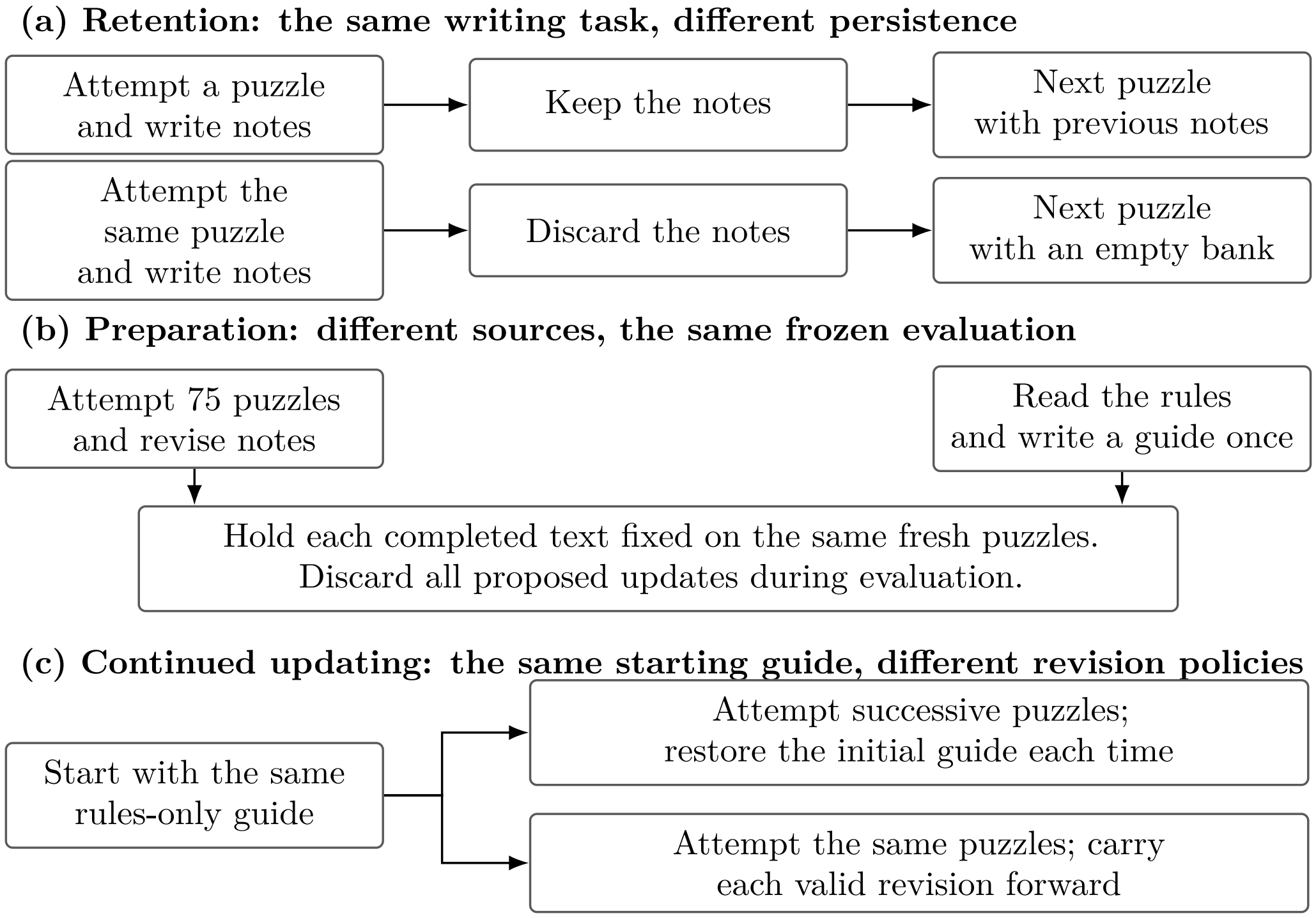

We first describe the single-turn plan-and-notes loop, then the three controlled comparisons summarised in Figure~\ref{fig:protocol}, and finally our statistical units and scope.

\subsection{One response contains a plan and replacement notes}
In every memory-writing condition, the model receives the Sokoban instructions $P$, the current board $x_t$, and the current \emph{memory bank} $B_{t-1}$. Each attempt runs in a fresh conversation with no search or execution tools; $B_{t-1}$ is the sole channel carrying information between episodes. On attempt $t$, the model draws a complete push plan $\widehat{s}_t$ and a full replacement bank $B_t$ from its response distribution $F$:
\[
 (\widehat{s}_t,B_t)\sim F(\,\cdot\mid P,x_t,B_{t-1}).
\]
The bank may be any valid JSON value, with no prescribed schema: the model can add, edit, reorganise, compress, or delete entries freely. In updating conditions, a schema-valid replacement commits before offline grading regardless of whether $\widehat{s}_t$ is correct; schema-invalid responses leave $B_{t-1}$ unchanged. Fixed and discard conditions restore the initial bank (or \texttt{\{\}}) on the next episode.

\paragraph{What the model writes and edits.}
Because the entire bank appears in each prompt with no separate retrieval call, memory changes are observable directly as diffs between $B_{t-1}$ and $B_t$. Calling the cell behind a box the \emph{support square}, after episode 1 of one retained-note history the model wrote: ``Before each push, verify the player can reach the support square without crossing a box.'' Table~\ref{tab:memory-trace} illustrates subsequent additions, deletions, and coordinate-stripping rewrites from the same history.

\begin{table}[!htb]
\centering\small
\begin{tabular}{>{\raggedright\arraybackslash}p{0.18\linewidth}>{\raggedright\arraybackslash}p{0.74\linewidth}}
\toprule
Change & Example from the saved banks \\
\midrule
Add advice\newline Episode 2 &
The replacement adds: ``For goals beyond a one-cell gateway, route a box through the gateway before filling goals that could restrict staging access.'' \\
\addlinespace
Delete a note\newline Episode 13 &
The supplied bank contains a \texttt{puzzle\_note} beginning ``PZ-1012 appears unsolvable: \ldots''. The replacement omits this field and its text while retaining general heuristics. This removes the previous puzzle's note without stating why it was dropped. \\
\addlinespace
Rewrite advice\newline Episode 19 &
\emph{Before:} ``When one goal serves as the support square for the final push into another goal, fill the supported goal first; here the box for [4,8] had to be pushed from [4,7] while [4,6] remained open.''\newline
\emph{After:} ``When one goal serves as the support square for the final push into another goal, fill the supported goal first.''\newline
The general instruction is kept, while the board coordinates are removed. \\
\bottomrule
\end{tabular}
\caption{Illustrative memory changes from one retained-note history (H03). Quoted text is model-written and unverified; the deletion row quotes only the start of the removed note. Provenance appears in Appendix~\ref{app:memory-trace}.}
\label{tab:memory-trace}
\end{table}

A proposed plan lists box coordinates and push directions (up to 512 pushes). An offline simulator replays every push, checking that the source holds a box, the destination is empty floor, and the player can walk to the support square without crossing walls or boxes. A \emph{verified solve} requires every push to be legal and every box to finish on a goal; other valid responses are classified as \emph{illegal plans} or \emph{legal unfinished plans}.

All experiments use \texttt{gpt-5.6-sol} at low reasoning effort via \texttt{codex exec --ephemeral}, with a soft allowance of 40,000 generated tokens per solving attempt (reasoning tokens are already counted inside generated tokens, and cached input inside input tokens). Appendix~\ref{app:methods} documents simulator and generator settings, and Appendix~\ref{app:recorded-prompts} reproduces the exact prompt templates.

\subsection{Retain or discard under the same writing instructions}
\textbf{Retention ($M_0$)} starts from \texttt{\{\}} and carries each valid replacement bank into the next puzzle. \textbf{Write-and-discard (WD)} receives the identical prompt wording, including instructions to maintain persistent memory, while the runner silently discards every replacement and supplies \texttt{\{\}} on every episode. \textbf{Solution-only ($N$)} asks for a plan without notes. Comparing $M_0$ against WD isolates state persistence; comparing WD against $N$ isolates the effect of the note-writing prompt itself.

We call an ordered 75-puzzle sequence and its responses a \emph{history}, with each puzzle position an \emph{episode}. Six independent histories (two pilot histories H01--H02 and four replication histories H03--H06) test all three conditions on the same ordered boards, with condition and history order randomised at each episode. Each sequence progresses through five difficulty tiers of 15 puzzles each: hard-3 (3 boxes), hard-4 (4 boxes), advanced (4 boxes), very hard (5 boxes), and extreme (5 boxes). This curriculum mirrors progressing to harder tasks as notes mature, though it does not measure learning at fixed difficulty.

\subsection{Compare completed banks with rules-only preparation}
To test whether puzzle attempts yield better advice than reading the rules alone, we freeze each completed bank or guide and test all texts on the same fresh held-out boards (discarding any replacements proposed during evaluation). A \textbf{standard rules-only guide} is drafted in one fresh call from the rules and format instructions alone, with no puzzles, attempts, or saved notes. A \textbf{concise rules-only guide} adds one sentence to the preparation prompt: ``Aim for a final bank of about 2,859 characters when serialized as compact JSON'' (the rounded median length of the two pilot experience banks, fixed before the replication). Returned guides are used verbatim without truncation.

We run two frozen-evaluation studies:
\begin{enumerate}
\item \textbf{45-board replication study:} compares four new experience banks (from H03--H06), four new standard guides, and four new concise guides on 45 fresh boards (15 each of advanced, very hard, extreme), alongside an empty control and six archived texts from H01--H02 (Appendix~\ref{app:replication}).
\item \textbf{72-board focused study:} independently constructs six new experience banks (450 construction calls) and twelve new concise guides (12 calls) and evaluates all 18 texts on 72 fresh boards (24 each of advanced, very hard, extreme), with no selection by construction score (Appendix~\ref{app:focused-guidance}).
\end{enumerate}

\subsection{Keep an initial guide fixed or allow it to evolve}
Our third study uses five independent 75-puzzle \emph{history blocks}, each pairing one freshly prepared concise rules-only guide with four conditions on the same ordered boards (1,500 solving calls total): \textbf{Empty fixed} (WD), \textbf{Empty updating} ($M_0$), \textbf{Guided fixed} (the initial guide restored before every episode), and \textbf{Guided updating} (starting from the identical guide and retaining valid revisions). All four arms use the same plan-and-notes solver prompt. The prespecified primary contrast is guided updating minus guided fixed; empty updating minus empty fixed is secondary, and their within-block difference tests whether starting from a guide changes the benefit of updating (Appendix~\ref{app:continued-updating}).

\subsection{Statistical units and scope}
Because successive episodes within a history share evolving notes, we treat whole histories, never individual puzzles, as independent replications in the retention and continued-updating analyses, reporting exploratory Student-$t$ intervals across history-level differences (with 5 degrees of freedom for six histories and 4 for five blocks; Appendix~\ref{app:statistics}). In the frozen-guidance studies, we weight difficulty strata equally and use a crossed bootstrap that resamples whole constructed texts within each family and shared boards within each stratum, capturing both artifact-to-artifact and board-to-board variation. All scheduled attempts remain in every denominator; no texts or runs are dropped post hoc.

Several scope boundaries apply across all three studies and are discussed together in Section~\ref{sec:discussion}: experiments cover one model configuration and one planning domain; randomised interleaving mitigates time-of-collection drift without guaranteeing an immutable provider backend; procedures are compared at their realised token usage and bank lengths rather than forcing equal computation or equal character counts; and the small numbers of independent histories and constructions (4--12 per family) mean confidence intervals are approximate and non-significant differences do not establish equivalence.

\section{Keeping notes improves performance beyond writing them}
\label{sec:results}\label{sec:replication-retention}
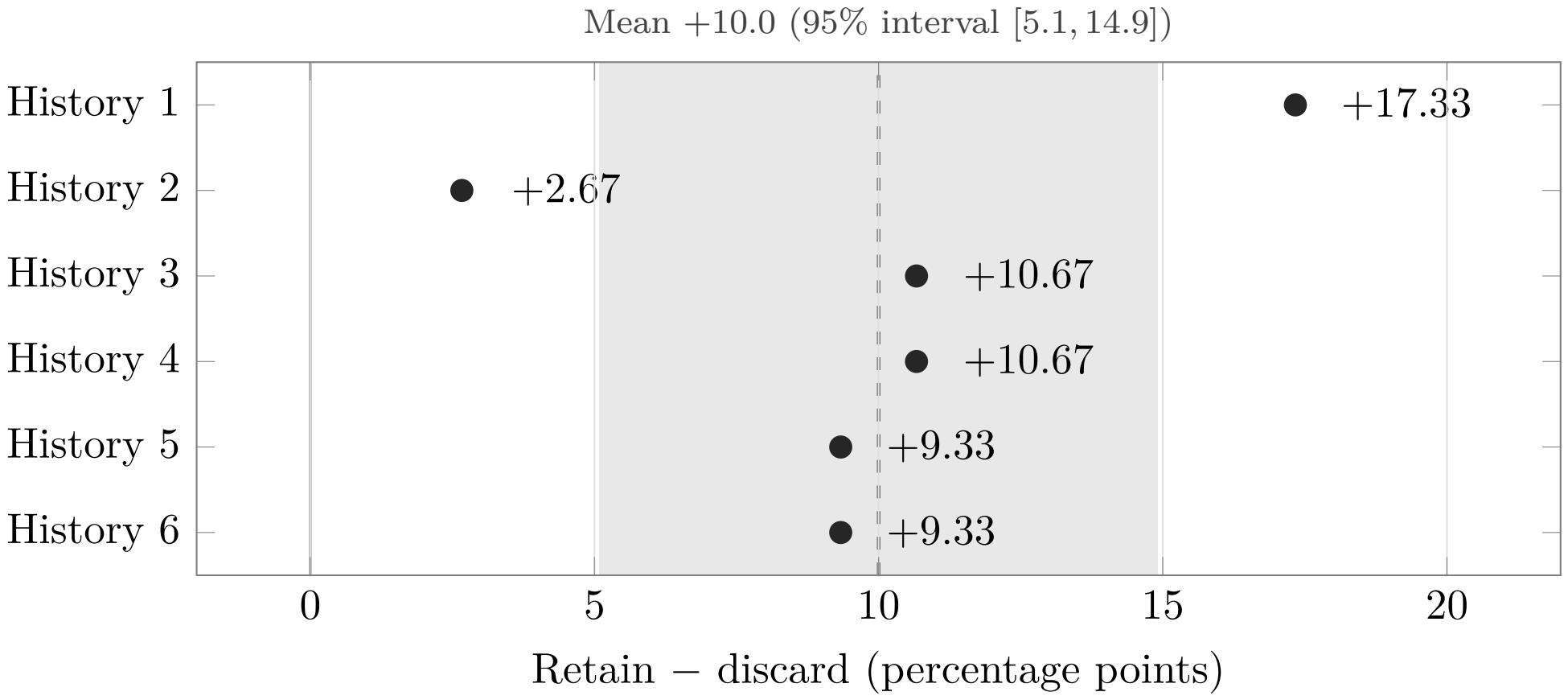
\begin{figure}[!htb]
\centering
\begin{tikzpicture}
\begin{axis}[
 width=.84\linewidth,height=5.8cm,
 xmin=-2,xmax=22,ymin=.5,ymax=6.5,
 xtick={0,5,10,15,20},ytick={1,2,3,4,5,6},
 yticklabels={History 6,History 5,History 4,History 3,History 2,History 1},
 xlabel={Retain $-$ discard (percentage points)},
 tick label style={font=\small},label style={font=\small},
 xmajorgrids=true,grid style={black!12},axis line style={black!50},
 axis on top,clip=false]
\fill[black!9] (axis cs:5.09,.5) rectangle (axis cs:14.91,6.5);
\draw[black!45,line width=.6pt] (axis cs:0,.5) -- (axis cs:0,6.5);
\addplot[black!65,dashed,line width=.8pt,forget plot] coordinates {(10,.5) (10,6.5)};
\node[anchor=south,font=\scriptsize,black!75] at (axis cs:10,6.55) {Mean $+10.0$ (95\% interval $[5.1, 14.9]$)};
\addplot[only marks,mark=*,mark size=2.5pt,black!85] coordinates
 {(17.3333333,6) (2.6666667,5) (10.6666667,4)
  (10.6666667,3) (9.3333333,2) (9.3333333,1)};
\node[anchor=west,font=\small] at (axis cs:17.85,6) {$+17.33$};
\node[anchor=west,font=\small] at (axis cs:3.25,5) {$+2.67$};
\node[anchor=west,font=\small] at (axis cs:11.2,4) {$+10.67$};
\node[anchor=west,font=\small] at (axis cs:11.2,3) {$+10.67$};
\node[anchor=west,font=\small] at (axis cs:9.85,2) {$+9.33$};
\node[anchor=west,font=\small] at (axis cs:9.85,1) {$+9.33$};
\end{axis}
\end{tikzpicture}
\caption{Keeping notes improves performance in all six histories. Each point gives the retention-minus-discard difference over 75 matched puzzles. The solid line marks zero, the dashed line marks the 10-percentage-point mean, and the shaded band shows the exploratory 95\% history-level $t$-interval $[5.09, 14.91]$. Histories 1--2 come from the pilot study (Appendix~\ref{app:prospective}) and histories 3--6 from the replication (Appendix~\ref{app:replication}).}
\label{fig:retention-histories}
\end{figure}

Across all six 75-puzzle histories, retaining self-written notes solved 396/450 puzzles (\textbf{88.0\%}), compared with 351/450 (\textbf{78.0\%}) for write-and-discard and 326/450 (\textbf{72.4\%}) for solution-only solving (Table~\ref{tab:retention-main}). Keeping notes beat write-and-discard by \textbf{+10.0 percentage points} overall and improved performance in every single history, with per-history gains ranging from +2.67 to +17.33 points (Figure~\ref{fig:retention-histories}; standard deviation 4.68, exploratory 95\% $t$-interval $[5.09, 14.91]$).

\begin{table}[htbp]
\centering\small
\begin{tabular}{lrr}
\toprule
Condition & Verified solves & Rate \\
\midrule
Retention $M_0$ & 396/450 & 88.0\% \\
Write-and-discard $\mathrm{WD}$ & 351/450 & 78.0\% \\
Solution only $N$ & 326/450 & 72.4\% \\
\bottomrule
\end{tabular}
\caption{Combined retention results across six independently started 75-puzzle histories (H01--H06). Within each history, all three conditions attempt the same puzzles in the same order. All 1,350 scheduled attempts remain in the denominators.}
\label{tab:retention-main}
\end{table}

Two details stand out. First, merely asking the model to write notes and throwing them away ($\mathrm{WD}$) outperformed solution-only solving ($N$) by \textbf{5.6 percentage points} (78.0\% versus 72.4\%, positive in five of six histories; Tables~\ref{tab:replication-retention} and~\ref{tab:interleaved-retention}). A naive comparison of retention against solution-only solving would report a 15.6-point gain and misattribute roughly a third of it to memory persistence rather than the note-writing prompt itself.

Second, almost the entire persistence gain came from preventing illegal moves: retention produced \textbf{37 illegal plans} versus \textbf{83 for write-and-discard}, while legal unfinished plans were nearly identical (17 versus 14). Retention also used roughly 11\% more tokens per attempt (approximately 9,066 versus 8,157 input-plus-generated tokens).

This persistence advantage is not an isolated cohort effect. In the independent five-history continued-updating study (Section~\ref{sec:continued-updating}), empty-start updating again beat write-and-discard by \textbf{+13.60 percentage points} (89.9\% versus 76.3\%, positive in four histories and tied in one), cutting illegal plans from 71 to 27. Viewed across both separate studies together (11 independent histories, 825 matched attempts per condition), retaining self-written notes won 10 times and tied once, solving 733/825 (88.8\%) versus 637/825 (77.2\%) and reducing illegal plans from 154 to 64, all without any correctness feedback.

\FloatBarrier
\section{Concise preparation narrows the advantage of experience banks}
\label{sec:replication-guidance}
Keeping self-written notes clearly helps, yet that alone does not establish that attempting 75 puzzles taught the model anything it could not already articulate from the rules. Our frozen-guidance studies test this directly by comparing completed experience banks against single-call rules-only guides on fresh boards.

\paragraph{How a weak baseline can fabricate a 23-point experience gain.}
In the 45-board replication study (four independent constructions per preparation method; Appendix~\ref{app:replication}), accumulated experience banks achieved \textbf{92.2\%} (166/180), crushing newly generated \emph{standard} rules-only guides at \textbf{68.9\%} (124/180, tied with the empty control at 31/45). The prespecified experience-minus-standard gap was \textbf{+23.33 percentage points} (crossed 95\% interval $[11.67, 36.67]$), with every experience bank beating every new standard guide.

On its own, that comparison would look like decisive evidence for learning from experience. Adding a single sentence requesting concise rules-only advice overturned that reading: four new \emph{concise} guides achieved \textbf{89.4\%} (161/180), slashing the experience advantage to \textbf{+2.78 points} (crossed interval $[-6.67, 12.78]$) and matching experience banks' illegal-plan count exactly (11 versus 11, compared with 51 for new standard guides). Even more strikingly, two archived standard guides from the earlier pilot scored \textbf{90.0\%} (81/90) on the exact same 45 boards, outscoring the archived experience banks (85.6\%, 77/90; Figure~\ref{fig:guidance-artifacts}). Thus, a single poorly calibrated or unlucky rules-only baseline can easily overstate the benefit of puzzle experience by more than 20 percentage points.

\paragraph{Larger 72-board replication against concise guides.}
To test the stronger concise baseline cleanly with fresh constructions and boards, we built six new experience banks (each through 75 puzzles) and twelve new concise guides (one call each), froze all 18 texts, and evaluated every text on the same 72 fresh boards (24 advanced, 24 very hard, 24 extreme; Appendix~\ref{app:focused-guidance}). Experience banks solved 360/432 attempts (\textbf{83.3\%}) and concise guides solved 704/864 (\textbf{81.5\%}; Table~\ref{tab:focused-guidance-main}). The prespecified difference was \textbf{+1.85 percentage points}, with an approximate 95\% crossed-bootstrap interval of $[-4.28, 7.87]$ (board-only $[-1.85, 5.44]$; artifact-only $[-1.16, 5.09]$).

\begin{table}[htbp]
\centering\small
\begin{tabular}{lrrr}
\toprule
Supplied guidance & Texts & Verified solves & Rate \\
\midrule
Experience banks & 6 & 360/432 & 83.3\% \\
Concise rules-only guides & 12 & 704/864 & 81.5\% \\
\bottomrule
\end{tabular}
\caption{Completed 72-board frozen guidance study. Each experience bank was built over 75 puzzle attempts; each concise guide used one rules-only call. Families are averaged equally so twelve guides do not carry twice the weight of six banks.}
\label{tab:focused-guidance-main}
\end{table}

\begin{figure}[!htb]
\centering
\begin{tikzpicture}
\begin{axis}[
 width=.84\linewidth,height=4.8cm,
 xmin=.45,xmax=2.68,ymin=68,ymax=94,
 xtick={1,2},xticklabels={Experience banks ($n=6$),Concise rules-only guides ($n=12$)},
 ytick={70,75,80,85,90},yticklabels={70\%,75\%,80\%,85\%,90\%},
 ylabel={Verified solve rate (72 boards)},
 tick label style={font=\small},label style={font=\small},
 ymajorgrids=true,grid style={black!12},axis line style={black!50},
 clip=false]
\draw[black!85,line width=1.4pt] (axis cs:.76,83.33) -- (axis cs:1.24,83.33);
\node[anchor=west,font=\footnotesize\bfseries] at (axis cs:1.27,83.33) {83.3\%};
\draw[black!85,line width=1.4pt] (axis cs:1.68,81.48) -- (axis cs:2.32,81.48);
\node[anchor=west,font=\footnotesize\bfseries] at (axis cs:2.35,81.48) {81.5\%};
\addplot[only marks,mark=*,mark size=2.4pt,black!85] coordinates
 {(.85,83.33) (.91,79.17) (.97,83.33) (1.03,81.94) (1.09,83.33) (1.15,88.89)};
\addplot[only marks,mark=o,mark size=2.4pt,very thick,black!85] coordinates
 {(1.725,73.61) (1.775,81.94) (1.825,83.33) (1.875,77.78) (1.925,79.17) (1.975,79.17)
 (2.025,86.11) (2.075,81.94) (2.125,84.72) (2.175,81.94) (2.225,80.56) (2.275,87.50)};
\end{axis}
\end{tikzpicture}
\caption{Every independent construction in the 72-board study (left to right in artifact-ID order; horizontal offsets only separate points). Horizontal bars mark family means: 83.3\% for experience banks (57--64/72 boards) versus 81.5\% for concise rules-only guides (53--63/72 boards), a $+1.85$-point difference with approximate 95\% crossed-bootstrap interval $[-4.28, 7.87]$.}
\label{fig:focused-guidance-artifacts}
\end{figure}
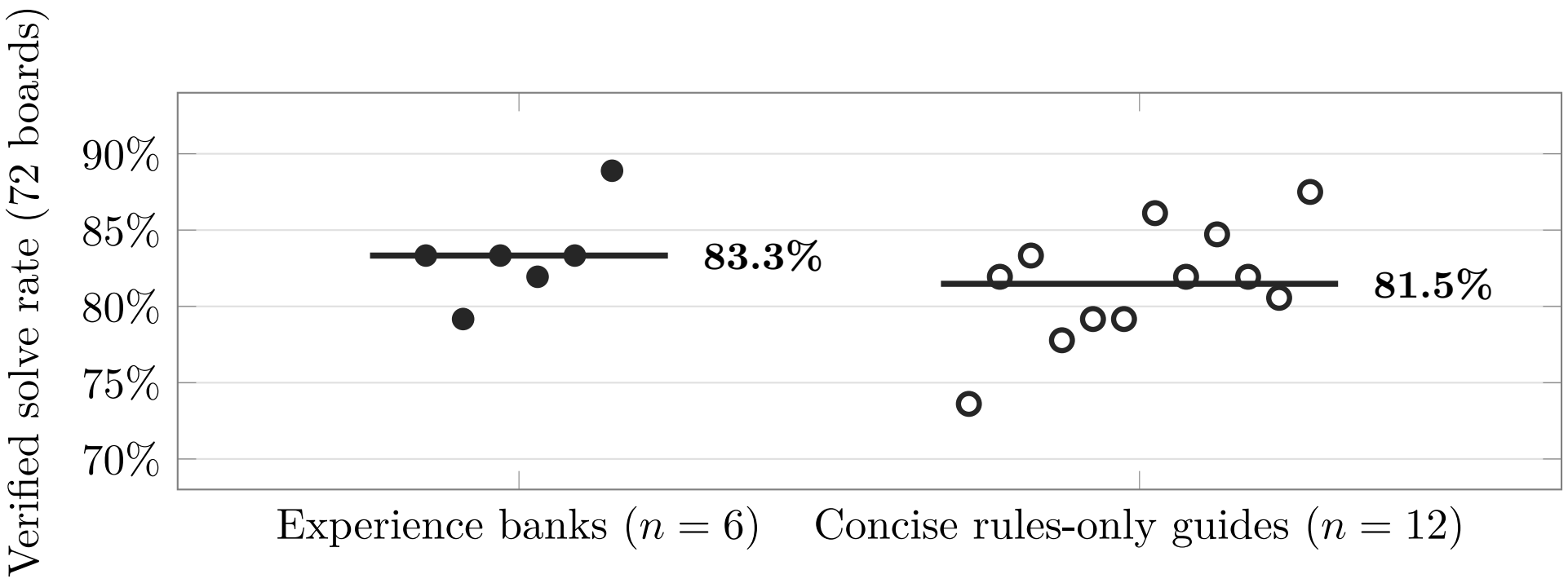

Individual constructions overlapped heavily across the two families: experience banks solved 57--64 of the 72 boards, and concise guides solved 53--63 (Figure~\ref{fig:focused-guidance-artifacts}). By difficulty stratum, the mean experience-minus-concise difference was +4.51 points on advanced boards, $-1.74$ on very hard, and +2.78 on extreme. Both families contain concrete reminders about support-square reachability and push legality (Table~\ref{tab:guide-excerpts}), though their realised sizes still differed (experience banks ranged from 1,235 to 5,281 compact JSON characters, whereas concise guides ran 4,927 to 5,752 despite the 2,859-character soft target; standard guides in the 45-board study exceeded 10,000 characters). Building the six experience banks consumed 4.10M recorded tokens across 450 puzzle-solving calls, whereas preparing all twelve concise guides required 60.8k tokens across twelve calls. Overall, the 72-board comparison leaves any frozen-board advantage of experience over concise rules-only preparation unresolved.

\begin{table}[htbp]
\centering\small
\begin{tabular}{>{\raggedright\arraybackslash}p{0.19\linewidth}>{\raggedright\arraybackslash}p{0.73\linewidth}}
\toprule
Fixed text & Exact advice excerpt \\
\midrule
Experience H03 & ``Before each push, verify the destination, support square, and a walking route to that support square.'' \\
Standard H03 & ``A geometrically open destination is insufficient; the push is illegal if the player cannot reach the support square.'' \\
Concise H03 & ``For each intended push, recompute player reachability with boxes treated as walls. If support is unreachable, plan pushes that open a route rather than assuming the player can teleport.'' \\
\bottomrule
\end{tabular}
\caption{Illustrative complete passages on support-square access from \texttt{EXPERIENCE-H03}, \texttt{SINGLE-H03}, and \texttt{CONCISE-H03} (the H03 index on guides is nominal and does not imply exposure to H03 puzzles). Provenance appears in Appendix~\ref{app:guide-excerpts}.}
\label{tab:guide-excerpts}
\end{table}
\FloatBarrier

\section{Does continued updating help once a useful guide is available?}
\label{sec:continued-updating}
If a single-call concise guide already approaches frozen experience banks, does allowing the model to keep revising that guide during a 75-puzzle sequence help, or can ongoing revisions degrade an already useful prompt? Across five matched history blocks (1,500 scheduled solving calls), we crossed starting state (\emph{empty} versus a shared \emph{concise rules-only guide}) with update policy (\emph{fixed} versus \emph{updating}; Table~\ref{tab:continued-updating-main}).

\begin{table}[htbp]
\centering\small
\begin{tabular}{llrr}
\toprule
Starting guidance & Treatment of replacement notes & Verified solves & Rate \\
\midrule
Empty & Discard; supply empty bank & 286/375 & 76.3\% \\
Empty & Retain for the next puzzle & 337/375 & 89.9\% \\
Concise rules-only guide & Discard; restore initial guide & 322/375 & 85.9\% \\
Concise rules-only guide & Retain for the next puzzle & 326/375 & 86.9\% \\
\bottomrule
\end{tabular}
\caption{Completed continued-updating results across five matched 75-puzzle histories (375 attempts per condition). Every condition writes a plan and proposed replacement notes; within each history, both guided conditions begin with the exact same concise guide.}
\label{tab:continued-updating-main}
\end{table}

On aggregate over all 75 episodes, updating an initial concise guide solved 326/375 puzzles (\textbf{86.9\%}) versus 322/375 (\textbf{85.9\%}) for keeping the guide fixed: a prespecified primary difference of \textbf{+1.07 percentage points} (approximate 95\% $t$-interval $[-9.10, 11.23]$), helping in two blocks (+14.67, +2.67) and hurting in three ($-4.00, -5.33, -2.67$; Table~\ref{tab:cug-histories}). By contrast, updating from an empty start raised performance from 76.3\% to \textbf{89.9\%} (+13.60 points, interval $[0.75, 26.45]$). Crucially, the observed updating gain was smaller with an initial guide than from an empty start in \textbf{every single block}, yielding an exploratory within-block interaction of \textbf{$-12.53$ percentage points} (interval $[-24.22, -0.85]$). In fact, empty-start updating matched or beat guided updating in all five blocks (72 versus 72, 63 versus 63, 68 versus 66, 68 versus 60, and 66 versus 65).

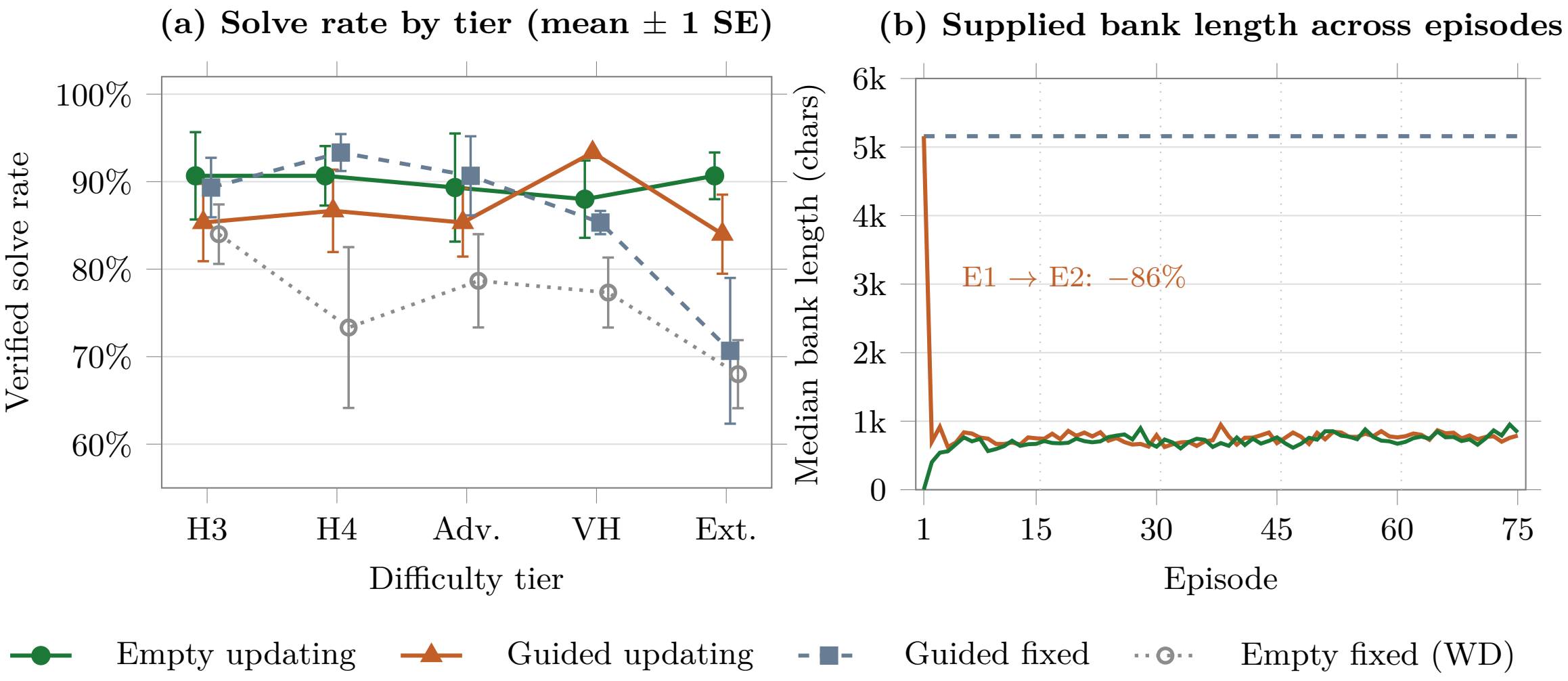
\begin{figure}[!htbp]
\centering
\definecolor{emptyfixed}{RGB}{140,140,140}
\definecolor{emptyupdate}{RGB}{27,120,55}
\definecolor{fixedguide}{RGB}{102,125,148}
\definecolor{evolvingguide}{RGB}{194,95,40}
\begin{minipage}[t]{.495\linewidth}
\centering
\begin{tikzpicture}
\begin{axis}[
 width=\linewidth,height=5.6cm,
 xmin=.65,xmax=5.35,ymin=55,ymax=102,
 xtick={1,2,3,4,5},
 xticklabels={H3,H4,Adv.,VH,Ext.},
 ytick={60,70,80,90,100},
 yticklabels={60\%,70\%,80\%,90\%,100\%},
 ylabel={Verified solve rate},
 xlabel={Difficulty tier},
 title={(a) Solve rate by tier (mean $\pm$ 1 SE)},
 title style={font=\footnotesize\bfseries},
 tick label style={font=\footnotesize},label style={font=\footnotesize},
 ymajorgrids=true,grid style={black!12},axis line style={black!50},
 tick align=outside,
 legend to name=cuglegend,
 legend style={draw=none,font=\footnotesize,legend columns=4,column sep=.9em},
 legend cell align=left]
\addplot[color=emptyupdate,line width=1.15pt,mark=*,mark size=2.1pt,
 error bars/.cd,y dir=both,y explicit,
 error bar style={line width=.65pt},
 error mark options={rotate=90,mark size=1.6pt,line width=.65pt}]
 coordinates {(0.91,90.67) +- (0,4.99) (1.91,90.67) +- (0,3.40) (2.91,89.33) +- (0,6.18) (3.91,88.00) +- (0,4.42) (4.91,90.67) +- (0,2.67)};
\addlegendentry{Empty updating}
\addplot[color=evolvingguide,line width=1.15pt,mark=triangle*,mark size=2.5pt,
 error bars/.cd,y dir=both,y explicit,
 error bar style={line width=.65pt},
 error mark options={rotate=90,mark size=1.6pt,line width=.65pt}]
 coordinates {(0.97,85.33) +- (0,4.42) (1.97,86.67) +- (0,4.71) (2.97,85.33) +- (0,3.89) (3.97,93.33) +- (0,0.00) (4.97,84.00) +- (0,4.52)};
\addlegendentry{Guided updating}
\addplot[color=fixedguide,line width=1.1pt,dashed,mark=square*,mark size=2.0pt,mark options={solid},
 error bars/.cd,y dir=both,y explicit,
 error bar style={solid,line width=.65pt},
 error mark options={rotate=90,mark size=1.6pt,line width=.65pt}]
 coordinates {(1.03,89.33) +- (0,3.40) (2.03,93.33) +- (0,2.11) (3.03,90.67) +- (0,4.52) (4.03,85.33) +- (0,1.33) (5.03,70.67) +- (0,8.33)};
\addlegendentry{Guided fixed}
\addplot[color=emptyfixed,line width=1.0pt,dotted,mark=o,mark size=2.0pt,mark options={solid},
 error bars/.cd,y dir=both,y explicit,
 error bar style={solid,line width=.65pt},
 error mark options={rotate=90,mark size=1.6pt,line width=.65pt}]
 coordinates {(1.09,84.00) +- (0,3.40) (2.09,73.33) +- (0,9.19) (3.09,78.67) +- (0,5.33) (4.09,77.33) +- (0,4.00) (5.09,68.00) +- (0,3.89)};
\addlegendentry{Empty fixed (WD)}
\end{axis}
\end{tikzpicture}
\end{minipage}\hfill
\begin{minipage}[t]{.495\linewidth}
\centering
\begin{tikzpicture}
\begin{axis}[
 width=\linewidth,height=5.6cm,
 xmin=0,xmax=76,ymin=0,ymax=6000,
 xtick={1,15,30,45,60,75},
 ytick={0,1000,2000,3000,4000,5000,6000},
 yticklabels={0,1k,2k,3k,4k,5k,6k},
 ylabel={Median bank length (chars)},
 xlabel={Episode},
 title={(b) Supplied bank length across episodes},
 title style={font=\footnotesize\bfseries},
 tick label style={font=\footnotesize},label style={font=\footnotesize},
 ymajorgrids=true,grid style={black!12},axis line style={black!50},
 tick align=outside]
\draw[black!22,dotted] (axis cs:15.5,0) -- (axis cs:15.5,6000);
\draw[black!22,dotted] (axis cs:30.5,0) -- (axis cs:30.5,6000);
\draw[black!22,dotted] (axis cs:45.5,0) -- (axis cs:45.5,6000);
\draw[black!22,dotted] (axis cs:60.5,0) -- (axis cs:60.5,6000);
\addplot[color=fixedguide,line width=1.15pt,dashed] coordinates {(1,5158) (75,5158)};
\addplot[color=evolvingguide,line width=1.15pt] coordinates {
 (1,5158) (2,702) (3,917) (4,623) (5,689) (6,837) (7,819) (8,761) (9,745) (10,668)
 (11,667) (12,690) (13,660) (14,763) (15,750) (16,743) (17,817) (18,738) (19,858) (20,786)
 (21,834) (22,778) (23,838) (24,715) (25,755) (26,695) (27,659) (28,668) (29,630) (30,796)
 (31,624) (32,664) (33,690) (34,697) (35,639) (36,705) (37,722) (38,946) (39,778) (40,659)
 (41,758) (42,760) (43,795) (44,834) (45,679) (46,755) (47,834) (48,773) (49,668) (50,830)
 (51,737) (52,844) (53,835) (54,771) (55,771) (56,818) (57,782) (58,854) (59,778) (60,764)
 (61,780) (62,820) (63,801) (64,729) (65,867) (66,823) (67,832) (68,748) (69,792) (70,736)
 (71,770) (72,781) (73,701) (74,757) (75,790)};
\addplot[color=emptyupdate,line width=1.1pt] coordinates {
 (1,2) (2,403) (3,541) (4,561) (5,663) (6,764) (7,706) (8,742) (9,564) (10,594)
 (11,636) (12,715) (13,640) (14,664) (15,669) (16,710) (17,682) (18,677) (19,685) (20,746)
 (21,709) (22,692) (23,706) (24,768) (25,790) (26,807) (27,733) (28,897) (29,684) (30,628)
 (31,733) (32,690) (33,603) (34,696) (35,744) (36,729) (37,624) (38,681) (39,641) (40,762)
 (41,653) (42,745) (43,673) (44,713) (45,765) (46,679) (47,613) (48,671) (49,758) (50,730)
 (51,853) (52,853) (53,789) (54,773) (55,737) (56,880) (57,771) (58,716) (59,707) (60,671)
 (61,698) (62,752) (63,775) (64,745) (65,849) (66,765) (67,770) (68,710) (69,735) (70,657)
 (71,749) (72,866) (73,791) (74,951) (75,837)};
\node[anchor=west,font=\scriptsize,color=evolvingguide] at (axis cs:4,3100) {E1 $\to$ E2: $-86\%$};
\end{axis}
\end{tikzpicture}
\end{minipage}

\vspace{4pt}
\pgfplotslegendfromname{cuglegend}
\caption{Exploratory trajectory analysis in the continued-updating study (five matched 75-puzzle histories). \textbf{(a)} Verified solve rate by difficulty tier (H3: hard-3, H4: hard-4, Adv.: advanced, VH: very hard, Ext.: extreme; 15 puzzles per tier per history; error bars show $\pm 1$ standard error across the five histories, slightly offset horizontally for legibility; counts in Table~\ref{tab:cug-tiers}). Both fixed conditions degrade on Extreme boards while empty-start updating stays tight near 90\%. \textbf{(b)} Median supplied compact-JSON bank length across Episodes 1--75 (vertical dotted lines mark tier boundaries; empty fixed stays at 2 characters). Guided updating collapses the 5,158-character initial guide down to 702 characters after Episode 1 alone and remains near empty-start updating thereafter.}
\label{fig:guidance-difficulty-reversal}
\end{figure}

\paragraph{An unexpected split across difficulty tiers.}
The 75-episode average conceals two sharp, opposing patterns across the curriculum (Figure~\ref{fig:guidance-difficulty-reversal}a; Table~\ref{tab:cug-tiers}):
\begin{enumerate}
\item \textbf{Early-tier drag from revising an inherited guide.} Across the first three tiers (hard-3, hard-4, advanced), keeping the concise guide fixed achieved \textbf{91.1\%} and empty-start updating achieved \textbf{90.2\%}, whereas revising the inherited guide fell behind both at \textbf{85.8\%}.
\item \textbf{Hard-tier divergence.} On the final two tiers (very hard and extreme), the ordering flipped. Fixed concise guidance dropped to \textbf{78.0\%} (and \textbf{70.7\%} on extreme, barely above empty-fixed's 68.0\%). Both updating arms held strong: \textbf{88.7\%} for guided updating (84.0\% on extreme) and \textbf{89.3\%} for empty-start updating, which stayed flat at \textbf{90.7\%} on extreme. Per-block counts sharpen this picture: empty-start updating beat fixed guidance on extreme in all five blocks (13--15 versus 6--13 out of 15), and guided updating beat fixed guidance on very hard in all five blocks (14/15 in every block versus 12--13/15), whereas seven of guided updating's ten extra extreme solves came from a single block (CUG-H01, where fixed guidance dropped to 6/15).
\end{enumerate}

\paragraph{Episode-1 collapse of the inherited guide.}
Inspecting the per-episode memory trajectories (Figure~\ref{fig:guidance-difficulty-reversal}b) reveals that guided updating did not gradually prune its initial guide over the 75-puzzle curriculum. In \textbf{all five histories}, the model discarded 82--91\% of the initial guide on \textbf{Episode 1 alone}: supplied lengths dropped immediately from 4,908--5,823 compact JSON characters on Episode 1 to 535--947 characters on Episode 2 (specifically, $4{,}908\to 702$, $5{,}823\to 535$, $5{,}243\to 947$, $5{,}158\to 817$, and $5{,}137\to 619$). Across Episodes 2--75, guided updating stayed between 308 and 1,301 characters (median supplied length \textbf{758}), nearly matching empty-start updating's 306--1,212 characters (median \textbf{715}) compared with 5,158 for guided fixed, and lowering mean recorded token usage by 9.7\% (8,683 versus 9,613 tokens per attempt; Table~\ref{tab:cug-usage}). In its weakest block (CUG-H04, 60/75 versus 68/75 for empty updating), the bank even collapsed by Episode 75 into a single 423-character puzzle-specific coordinate note.

This Episode-1 collapse sharpens the mechanistic puzzle left open by the experiment. Under unrestricted full-replacement updates, the model immediately replaces a dense 5,000-character initial guide with a compact summary similar in size to what it writes from scratch. Whether the late-tier advantage of both updating arms over fixed guidance reflects board-level heuristics acquired during attempts or simply avoiding \emph{context-length distraction} from carrying a 5,158-character static guide on hard five-box boards remains open, and can be separated cleanly in future work by evaluating a truly short (roughly 750-character) rules-only guide at fixed difficulty.

\FloatBarrier
\section{Relation to existing memory approaches}
\label{sec:related}
A growing line of work equips frozen language models with persistent textual memory. Reflexion uses environment feedback to write verbal reflections for subsequent attempts \citep{shinn2023reflexion}. Dynamic Cheatsheet maintains reusable notes without ground-truth feedback \citep{suzgun2026dynamic}; ReasoningBank extracts strategies from self-judged trajectories \citep{ouyang2026reasoningbank}; and Agentic Context Engineering separates generation, reflection, and incremental curation to avoid rewriting an entire memory at once \citep{zhang2026ace}. Design dimensions of agent memory representations and reorganisation are also surveyed by \citet{anthropic2026components}.

Our contribution is not a new memory architecture, but an experimental decomposition that isolates three claims often conflated when evaluating these systems. First, Dynamic Cheatsheet includes an empty-memory baseline with the same generator prompt while running curation in a separate call; our atomic single-response design holds the writing task identical across retention and write-and-discard, showing that the writing instruction alone accounts for a substantial share of naive gains over solution-only solving. Second, TextCraft compares experience-distilled handbooks written by an external teacher (with access to game outcomes) against a rules-only handbook \citep{artiles2026textcraft}. We bring that rules-only control to self-written, feedback-free memory and show how sensitive it is: a single-sentence concision change and replication across independent text constructions dramatically alter what appears to be learned from experience. Third, recent work documents that continuously updated memories can degrade or become unfaithful \citep{zhang2026faulty,zhao2026faithful}. Our $2\times 2$ continued-updating study directly connects to those findings, revealing an interaction with starting guidance and early-tier drag when revising a pre-existing guide alongside strong late-tier resilience.

\section{Discussion}
\label{sec:discussion}

\subsection{A three-control recipe for evaluating textual memory}
Our results argue that a single headline gain over an empty-memory baseline is an unreliable measure of whether a language model is learning from experience. Evaluations of self-written memory should match each control to its claim:
\begin{enumerate}
\item \textbf{Control for the writing task (persistence).} Compare retained memory against a matched write-and-discard arm before attributing gains to carried state.
\item \textbf{Compare against replicated, strong static comparators (preparation).} Treat a well-crafted rules-only guide as a non-trivial static comparator rather than benchmarking only against empty memory or a single unconstrained zero-shot prompt. Replicate independent text constructions and resample over both constructions and test items.
\item \textbf{Start from identical guidance when testing revision (updating).} Hold the initial text fixed across static and evolving arms, report both aggregate and regime-specific trajectories, and track memory length alongside accuracy and token expenditure.
\end{enumerate}

\subsection{Limitations and next steps}
Several boundaries limit what the present experiments establish and point directly to the next stage of work:

\paragraph{Scope and feedback.}
All main experiments use one model configuration (\texttt{gpt-5.6-sol}, low reasoning) on Sokoban without correctness feedback. Replicating across model families, higher reasoning budgets, and additional planning domains is necessary to test generality. Equally important is introducing verifier feedback (binary pass/fail or exact legality/deadlock errors): without feedback, the model cannot verify whether a candidate heuristic worked, which likely caps what experience can discover beyond a strong rules-only guide. (A supporting study on warm-starting new Sokoban histories from saved checkpoints of one source run appears in Appendix~\ref{app:warm}; its single-source design leaves reproducibility across source banks open.)

\paragraph{Confounded mechanisms and small replication counts.}
In our curriculum, puzzle difficulty increases alongside accumulated experience, so the tier reversal in Figure~\ref{fig:guidance-difficulty-reversal} does not isolate experience at fixed difficulty. Likewise, preparation and updating alter content, bank length, and token usage together; decoupling whether self-updating wins on Extreme boards through board-level heuristic discovery or through compressing bloated guides down to roughly 750 characters requires a stationary-difficulty evaluation with a length-matched (roughly 750-character) rules-only comparator. Finally, although randomised interleaving reduces collection-time confounding, provider logs do not certify an immutable model backend, and our 4--12 independent constructions per family leave moderate effects (several percentage points) statistically unresolved.

\section{Conclusion}
Self-written memory reliably improves one-shot Sokoban planning even without correctness feedback or weight updates, raising solve rates by 10 to 14 percentage points over write-and-discard across eleven histories in two studies primarily by slashing illegal plans. Yet this persistence gain does not by itself show that puzzle attempts produce better guidance than reading the rules once, or that revising an already useful guide improves aggregate performance. A one-sentence concision prompt removes most of the apparent frozen-board advantage over rules-only guides, and updating an existing guide immediately discards 82--91\% of the inherited text on Episode 1, trailing fixed guidance on earlier tiers before pulling ahead on the hardest puzzles. Separating persistence, replicated static preparation, and continued revision provides a sharper foundation for measuring whether frozen language models truly learn on the job.

\section*{Data and Code Availability}

The experimental archives contain puzzle instances, recorded requests and responses, memory trajectories, verifier outputs, experimental protocols, and analysis code. Offline reanalysis and independent solution replay reproduced all reported results in the studies documented in Appendix~\ref{app:archive-availability}.

\clearpage
\appendix

\section*{Guide to the appendix}
The appendix documents the comparisons reported in the main text: retention, rules-only preparation, continued updating, and the supporting $M_{10}$ and $M_{75}$ Sokoban warm-start study. The main experiments retain their protocols, individual construction outcomes, uncertainty specifications and recorded costs. The pilot record supplies the provenance of the archived texts reused in the 45-board comparison. Re-evaluating a saved text does not add an independent construction.

\begin{table}[H]
\centering\small
\begin{tabular}{>{\raggedright\arraybackslash}p{0.28\linewidth}>{\raggedright\arraybackslash}p{0.58\linewidth}}
\toprule
Comparison & Details \\
\midrule
Combined retention & All six histories, combined estimate and uncertainty (Appendix~\ref{app:statistics}); component records in Appendices~\ref{app:replication} and~\ref{app:prospective}. \\
Retention and 45-board guidance & Four histories H03--H06, new and archived guidance, exact outcomes and analysis (Appendix~\ref{app:replication}). \\
Focused concise guidance & Six experience banks and twelve concise guides on 72 fresh boards (Appendix~\ref{app:focused-guidance}). \\
Continued updating & Five completed 75-puzzle blocks, individual effects, uncertainty and recorded costs (Appendix~\ref{app:continued-updating}). \\
Pilot and fixed guidance & H01--H02 retention, archived-guide preparation and the 90-board comparison (Appendix~\ref{app:prospective}). \\
Warm starts & Supporting Sokoban checkpoints $M_{10}$ and $M_{75}$ against empty-start $M_0$ (Appendix~\ref{app:warm}). \\
\bottomrule
\end{tabular}
\caption{Retained comparisons. Implementation, statistical interpretation, archives and exact prompts are documented in the following appendices.}
\label{tab:supplement-map}
\end{table}
\clearpage

\section{Focused comparison with concise rules-only guidance}
\label{app:focused-guidance}

\subsection{Design and preparation}
This completed study compares six new experience banks with twelve new concise rules-only guides on 72 fresh Sokoban boards. Each bank is constructed through 75 puzzle attempts with retained notes; each guide is prepared in one request containing the rules and preparation instructions, without supplied puzzle attempts. The six construction histories use distinct puzzles and start independently. Each contains 15 puzzles in each of five tiers, in order: hard-3, hard-4, advanced, very hard and extreme. The evaluation uses 24 new boards in each of advanced, very hard and extreme. Thus the allocation is 450 construction calls, twelve guide calls and $18\times72=1,296$ evaluations, or 1,758 scheduled calls on 522 distinct boards.

The history order is randomised at each episode position. Guide calls occur after rounds 5, 11, 17, 23, 28, 34, 40, 46, 51, 57, 63 and 69, with guide identities independently shuffled across those positions. After preparation closes, both the board order and the order of the 18 artifacts within each board are randomised. Every available artifact is evaluated; none is selected by its construction score. Artifact numbering in this appendix is local to this study: experience banks 1--6 correspond to \texttt{FG-BANK-01}--\texttt{06}, and concise guides 1--12 to \texttt{FG-GUIDE-01}--\texttt{12}. Matching numerical suffixes do not pair banks with guides.

The study reuses the archived joint solving-and-writing, concise preparation and frozen-evaluation prompts without changes. Each call uses a fresh conversation. The recorded configuration is GPT-5.6-sol, low reasoning and the default service tier, with soft generated-token allowances of 40,000 for solving and 4,750 for guide preparation, a 512-push limit and a 7,200-second timeout. The experimental procedure performs no model-weight updates. Verifier results and reference solutions are never supplied to the model. A valid replacement bank commits before offline grading, whether or not the accompanying solution succeeds. An invalid construction response preserves the preceding bank. Evaluation-time replacements are discarded.

The concise prompt retains the soft target of approximately 2,859 compact JSON characters. Returned guides are accepted without truncation, rewriting or regeneration. Actual guide lengths range from 4,927 to 5,752 compact JSON characters; bank lengths range from 1,235 to 5,281. Consequently, this is a comparison of preparation procedures, not a comparison at equal realised length, content or computation. Construction produced 377/450 verified solves, 50 illegal plans and 23 legal unfinished plans, and all six banks and twelve guides were available for evaluation.

\subsection{Outcomes and statistical specification}
The primary outcome is a verified complete solve, with every scheduled evaluation retained in the denominator. Within each family, the estimator weights artifacts equally and gives the three difficulty strata equal weight. It subtracts the mean concise-guide rate from the mean experience-bank rate. Boards are matched across artifacts; the independent preparations within the two families are not paired.

For each of 20,000 bootstrap draws, the prespecified analysis resamples six whole banks and twelve whole guides independently within their families, and 24 boards within each difficulty stratum. The same board draw is used for both families. Linear 2.5th and 97.5th percentiles give the approximate 95\% crossed interval. Board-only and artifact-only intervals vary one sampling axis while fixing the other. With six and twelve preparations, these intervals remain approximate and do not guarantee coverage for arbitrary future preparation variability.

\begin{table}[htbp]
\centering\small
\begin{tabular}{lrrrr}
\toprule
Artifact & Advanced & Very hard & Extreme & All boards \\
\midrule
Experience bank 1 & 24/24 & 20/24 & 16/24 & 60/72 \\
Experience bank 2 & 22/24 & 18/24 & 17/24 & 57/72 \\
Experience bank 3 & 23/24 & 17/24 & 20/24 & 60/72 \\
Experience bank 4 & 22/24 & 19/24 & 18/24 & 59/72 \\
Experience bank 5 & 22/24 & 20/24 & 18/24 & 60/72 \\
Experience bank 6 & 23/24 & 22/24 & 19/24 & 64/72 \\
\midrule
Concise guide 1 & 21/24 & 17/24 & 15/24 & 53/72 \\
Concise guide 2 & 22/24 & 19/24 & 18/24 & 59/72 \\
Concise guide 3 & 21/24 & 20/24 & 19/24 & 60/72 \\
Concise guide 4 & 20/24 & 21/24 & 15/24 & 56/72 \\
Concise guide 5 & 22/24 & 18/24 & 17/24 & 57/72 \\
Concise guide 6 & 23/24 & 18/24 & 16/24 & 57/72 \\
Concise guide 7 & 23/24 & 18/24 & 21/24 & 62/72 \\
Concise guide 8 & 21/24 & 20/24 & 18/24 & 59/72 \\
Concise guide 9 & 22/24 & 22/24 & 17/24 & 61/72 \\
Concise guide 10 & 22/24 & 21/24 & 16/24 & 59/72 \\
Concise guide 11 & 20/24 & 21/24 & 17/24 & 58/72 \\
Concise guide 12 & 22/24 & 22/24 & 19/24 & 63/72 \\
\bottomrule
\end{tabular}
\caption{Verified solves in the completed 72-board study. Every artifact was available and evaluated on all 72 shared boards. Experience banks are written during 75 puzzle attempts; concise guides are prepared from rules alone in one call.}
\label{tab:focused-artifacts}
\end{table}

\begin{table}[htbp]
\centering\small
\begin{tabular}{lrrr}
\toprule
Difficulty & Experience banks & Concise guides & Difference (pp) \\
\midrule
Advanced & 136/144 & 259/288 & $+4.51$ \\
Very hard & 116/144 & 237/288 & $-1.74$ \\
Extreme & 108/144 & 208/288 & $+2.78$ \\
\midrule
All boards & 360/432 & 704/864 & $+1.85$ \\
\bottomrule
\end{tabular}
\caption{Completed focused-guidance results by difficulty. Denominators combine six banks or twelve guides on the same 24 boards per stratum. Difference means experience minus concise in percentage points (pp), not a difference in the raw solve counts.}
\label{tab:focused-strata}
\end{table}

The prespecified comparison yielded an observed difference of $+1.85$ percentage points: 83.3\% for experience banks and 81.5\% for concise guides. The approximate crossed 95\% interval is $[-4.28,7.87]$ points; the board-only interval is $[-1.85,5.44]$, and the artifact-only interval is $[-1.16,5.09]$. The analysis conditional on available artifacts is identical because all 18 preparations were available. These results leave the direction and size of the procedure difference unresolved. They establish neither equivalence nor noninferiority: the five-point effect used for planning was not an equivalence margin.

\begin{table}[htbp]
\centering\small
\begin{tabular}{lrr}
\toprule
Evaluation outcome & Experience banks & Concise guides \\
\midrule
Verified solve & 360 & 704 \\
Illegal plan & 44 & 116 \\
Legal unfinished & 27 & 41 \\
Invalid response & 0 & 0 \\
\midrule
\multicolumn{3}{l}{\emph{First failed check within illegal plans}} \\
Destination occupied by a box & 0 & 2 \\
Destination is a wall & 15 & 48 \\
Source contains no box & 11 & 25 \\
Source is a wall & 1 & 2 \\
Player support occupied by a box & 3 & 1 \\
Player support unreachable & 5 & 14 \\
Player support is a wall & 9 & 24 \\
\bottomrule
\end{tabular}
\caption{Recorded evaluation outcomes and first illegal-push categories. The player support square is the square behind a box from which the player must push. Each illegal plan contributes one first failure; legal unfinished means every proposed push is legal but the goals are not all filled. The two families have different denominators, 432 and 864.}
\label{tab:focused-outcomes}
\end{table}

\subsection{Resources and provenance}
\begin{table}[htbp]
\centering\small
\begin{tabular}{lrrr}
\toprule
Stage & Calls & Input tokens & Generated tokens \\
\midrule
Experience construction & 450 & 2,089,541 & 2,009,629 \\
Concise preparation & 12 & 47,228 & 13,596 \\
Frozen evaluation & 1,296 & 6,508,249 & 6,895,951 \\
\midrule
Total & 1,758 & 8,645,018 & 8,919,176 \\
\bottomrule
\end{tabular}
\caption{Recorded expenditure in the focused study. Cached input is already included in input, and reasoning tokens are already included in generated tokens.}
\label{tab:focused-costs}
\end{table}

Recorded reasoning-token counts are 1,693,122 for construction, 672 for guide preparation and 6,394,583 for evaluation. Experience construction uses 4,099,170 recorded input-plus-generated tokens across six banks; concise preparation uses 60,824 across twelve guides. Construction also produces puzzle attempts, so these expenditures describe the procedures rather than isolating the cost of writing advice. All 1,758 scheduled calls were dispatched, with zero automatic retries. The elapsed interval between the first recorded start and last finish was 47.14 hours. Monetary cost for the authenticated route is not established by the archive.

Fresh-board selection uses deterministic streams and the first eligible candidates under the archived generator and qualifier. It excludes recorded exact states and wall-and-goal layouts under rotations and reflections, within the supplied archive's coverage. Independent replay checks every reference solution. Execution replay checks the assigned boards, call order, exact prompts, recorded settings, committed-bank lineage and memory isolation; the delivered report records no protocol deviations. The frozen manifest is \path{a293e1be1bd8826308398b568ebf3614e82a30ee904643dd85a617e3d2150fd4}. The archive includes the protocol, per-cell outcomes, analysis specification, raw invocations and exact artifact payloads. These results are kept separate from the 45-board replication and other historical cohorts.

\FloatBarrier
\section{Continued updating from concise guidance: completed study}
\label{app:continued-updating}

\subsection{Question and four conditions}
This study asks whether retaining proposed revisions improves performance when the model already starts with a concise rules-only guide. Five independently prepared guides are assigned, before outcomes, to five independent 75-puzzle histories. Each history contains 15 puzzles in each of hard-3, hard-4, advanced, very hard and extreme, in that order. Four conditions face the same ordered puzzles in each history:

\begin{table}[htbp]
\centering\small
\begin{tabular}{lp{0.66\linewidth}}
\toprule
Condition & Memory supplied before each attempt \\
\midrule
Empty fixed & The empty object on every episode; proposed replacements are discarded. \\
Empty updating & The empty object initially, then the condition's latest valid replacement bank. \\
Guided fixed & The same assigned concise guide on every episode; proposed replacements are discarded. \\
Guided updating & The identical assigned guide initially, then the condition's latest valid replacement bank. \\
\bottomrule
\end{tabular}
\caption{Conditions in the continued-updating study. All four use the same solver instructions and return both a solution and replacement memory. Fixed conditions are not told that their replacements are discarded.}
\label{tab:cug-conditions}
\end{table}

Guide/history pairing, history order at each episode position and condition order within each history/episode are randomised in the frozen schedule. Each condition maintains a separate bank and each request uses a fresh conversation. The concise preparation prompt is the same as in Appendix~\ref{app:focused-guidance}; the recorded solver configuration is GPT-5.6-sol with low reasoning, default service tier and the same token allowances, push limit and timeout described there. Verifier results are never supplied to the model, and the procedure performs no model-weight updates. A valid replacement in an updating condition commits before grading; an invalid response preserves the preceding bank. The full allocation is five guide calls and $5\times75\times4=1,500$ solver calls, with no automatic retries or additional experimental calls.

\subsection{Complete outcomes and individual blocks}
The completed schedule contains all five guide preparations and all 1,500 solving slots. Every guide preparation succeeded. The study returned 1,497 schema-valid plans; there were no retries. Tables~\ref{tab:cug-outcomes} and~\ref{tab:cug-histories} use every scheduled puzzle, including all five difficulty tiers. Earlier partial summaries are superseded by these complete-history results.

\begin{table}[htbp]
\centering\small
\begin{tabular}{lrrrr}
\toprule
Condition & Solved & Rate & Illegal & Unfinished \\
\midrule
Empty fixed & 286/375 & 76.3\% & 71 & 18 \\
Empty updating & 337/375 & 89.9\% & 27 & 9 \\
Guided fixed & 322/375 & 85.9\% & 39 & 13 \\
Guided updating & 326/375 & 86.9\% & 35 & 14 \\
\bottomrule
\end{tabular}
\caption{Recorded continued-updating outcomes. None of the delivered responses is schema-invalid. Illegal and legal unfinished have the meanings given in Table~\ref{tab:focused-outcomes}.}
\label{tab:cug-outcomes}
\end{table}

\begin{table}[htbp]
\centering\small
\begin{tabular}{lrrrrrrr}
\toprule
History & $A$ & $B$ & $C$ & $D$ & $D-C$ & $B-A$ & Interaction \\
\midrule
CUG-H01 & 57 & 72 & 61 & 72 & $+14.67$ & $+20.00$ & $-5.33$ \\
CUG-H02 & 63 & 63 & 66 & 63 & $-4.00$ & $0.00$ & $-4.00$ \\
CUG-H03 & 50 & 68 & 64 & 66 & $+2.67$ & $+24.00$ & $-21.33$ \\
CUG-H04 & 54 & 68 & 64 & 60 & $-5.33$ & $+18.67$ & $-24.00$ \\
CUG-H05 & 62 & 66 & 67 & 65 & $-2.67$ & $+5.33$ & $-8.00$ \\
\bottomrule
\end{tabular}
\caption{Verified solves out of 75 in each history: $A$ is empty fixed, $B$ empty updating, $C$ guided fixed and $D$ guided updating. The last three columns give differences in percentage points. History identities are local to this study; each has one independently assigned guide and puzzle sequence.}
\label{tab:cug-histories}
\end{table}

Guided updating yields four more solves overall than guided fixed, with mixed effects across histories. Empty updating yields 51 more solves than empty fixed, with positive effects in four histories and a tie in one. In every history, the observed guided updating effect is smaller than the empty-start updating effect. These are paired procedural comparisons, not evidence about which individual changes to the notes caused the differences.

\subsection{Prespecified analysis and uncertainty}
The prespecified primary contrast is guided updating minus guided fixed over all 75 episodes; empty updating minus empty fixed is secondary. For history $i$, let $A_i,B_i,C_i,D_i$ denote the 75-episode solve rates in the four conditions, in the order shown in Table~\ref{tab:cug-conditions}. Define
\[
 p_i=100(D_i-C_i),\qquad s_i=100(B_i-A_i),\qquad q_i=p_i-s_i.
\]
The primary estimate is the mean of the five $p_i$; the secondary and exploratory interaction estimates are the means of $s_i$ and $q_i$. The five joint guide/history preparations are the replication units. Individual episodes are not independent preparations, and the design does not separately identify guide and sequence variation.

The approximate 95\% interval is the history mean plus or minus $2.7764451052$ times the sample standard deviation divided by $\sqrt{5}$, using four degrees of freedom. The same descriptive calculation applies to the secondary contrast and interaction. The primary estimate is $+1.07$ points, with sample standard deviation 8.19 and interval $[-9.10,11.23]$. The secondary estimate is $+13.60$, with standard deviation 10.35 and interval $[0.75,26.45]$. The exploratory interaction is $-12.53$, with standard deviation 9.41 and interval $[-24.22,-0.85]$. The interaction is calculated directly within each block, rather than inferred from whether the two separate intervals contain zero.

Offline simulations found about 95\% coverage under the normal reference but about 72.5\% under skewed scenarios; they do not identify which scenario describes this study. The nominal intervals must therefore retain their approximate interpretation. All five blocks remain in the scheduled-denominator analysis. Because every guide preparation succeeded, the successful-guide conditional estimate and availability sensitivity equal the primary estimate. There is no equivalence margin, outcome-dependent exclusion, enlargement or pooling with historical cohorts.

\subsection{Exploratory difficulty summaries}
Table~\ref{tab:cug-tiers} reports the five tiers separately. Guided updating trails guided fixed in the first three tiers and leads in the last two. The curriculum changes difficulty as notes accumulate, so these descriptive comparisons do not identify an improvement from experience at a fixed difficulty or establish a tier-specific effect.

\begin{table}[htbp]
\centering\small
\begin{tabular}{lrrrrr}
\toprule
Tier & Empty fixed & Empty updating & Guided fixed & Guided updating & Difference \\
\midrule
Hard-3 & 63/75 & 68/75 & 67/75 & 64/75 & $-4.00$ \\
Hard-4 & 55/75 & 68/75 & 70/75 & 65/75 & $-6.67$ \\
Advanced & 59/75 & 67/75 & 68/75 & 64/75 & $-5.33$ \\
Very hard & 58/75 & 66/75 & 64/75 & 70/75 & $+8.00$ \\
Extreme & 51/75 & 68/75 & 53/75 & 63/75 & $+13.33$ \\
\bottomrule
\end{tabular}
\caption{Exploratory tier summaries, with 15 boards per tier in each of five histories. Difference is guided updating minus guided fixed in percentage points. The complete-history comparison remains primary.}
\label{tab:cug-tiers}
\end{table}

\subsection{Recorded expenditure and bank lengths}
Table~\ref{tab:cug-usage} separates guide preparation from solving. Input and generated totals count each recorded token once; cached input and reasoning are subsets of those fields. The complete recorded total is 13,173,279 input-plus-generated tokens. Of these, the five guide preparations account for 25,397 tokens; 1,497 solving responses account for 13,147,882.

\begin{table}[htbp]
\centering\small
\begin{tabular}{lrrr}
\toprule
Stage or condition & Input & Generated & Mean total \\
\midrule
Guide preparation & 19,705 & 5,692 & 5,079 \\
Empty fixed & 1,571,119 & 1,525,694 & 8,258 \\
Empty updating & 1,612,597 & 1,587,264 & 8,579 \\
Guided fixed & 1,962,447 & 1,632,819 & 9,613 \\
Guided updating & 1,628,636 & 1,627,306 & 8,683 \\
\bottomrule
\end{tabular}
\caption{Recorded token expenditure. Mean total is input plus generated tokens per response with usage, rounded to the nearest token. Solving means exclude guide preparation.}
\label{tab:cug-usage}
\end{table}

The five initial guides contain 4,908--5,823 compact JSON characters, despite the soft target of about 2,859. In guided updating, all five histories immediately replaced the initial guide on Episode 1 with a 535--947 character summary (drops of 82--91\%), and remained within 308--1,301 characters across Episodes 2--75 (compared with 306--1,212 for empty updating). Across all scheduled solving attempts, median supplied-bank length is 2 for empty fixed, 715 for empty updating, 5,158 for guided fixed and 758 for guided updating. Guided updating therefore changes both the wording and the amount of supplied context. Its mean recorded token expenditure is about 9.7\% below guided fixed; empty updating is about 3.9\% above empty fixed. These descriptive comparisons do not isolate a content effect or establish equal-computation performance.

\subsection{Archive and replay}
The completed archive contains the frozen schedule and prompts, all recorded requests and delivered responses, guide payloads, bank transactions, verifier grades and usage. Offline replay reproduced the per-slot CSV, statistical summary and analysis report exactly. A separate coordinate-based simulator replayed all 1,497 delivered puzzle plans, agreeing on 1,271 solves, 172 illegal plans and 54 legal unfinished plans, as well as their legal prefixes and first illegal-push indices. All 12,177 listed file checksums matched. These checks establish consistency of the archived record; they do not verify an immutable provider model.

The study manifest is \path{bc9a5676b215be427a167cf70da85de3bd0bd2cab2415b94d4c0b57d450bb5e2}. Continued updating changes the memory procedure and its computation together; this comparison does not by itself isolate task-derived content from rewriting effort or test frozen transfer of the final banks.

\FloatBarrier

\section{Four-history replication and 45-board guidance comparison}
\label{app:replication}

\subsection{Results and individual texts on 45 boards}
\label{app:45board-guidance}
The four completed experience banks solved 166/180 held-out attempts (92.2\%), compared with 124/180 (68.9\%) for standard rules-only guides and 161/180 (89.4\%) for concise guides. The denominator 180 combines four independently constructed texts on the same 45 boards. Table~\ref{tab:guidance-main} presents these comparisons and the shared empty control; Appendix~\ref{app:replication} reports every new and archived artifact.

\begin{table}[htbp]
\centering\small
\begin{tabular}{lrrr}
\toprule
Supplied guidance & Texts & Verified solves & Rate \\
\midrule
Experience banks & 4 & 166/180 & 92.2\% \\
Standard rules-only guides & 4 & 124/180 & 68.9\% \\
Concise rules-only guides & 4 & 161/180 & 89.4\% \\
Empty control & 1 & 31/45 & 68.9\% \\
\bottomrule
\end{tabular}
\caption{Newly constructed guidance on the same 45 fresh boards. Experience banks are the final notes from H03--H06. Both guide families are prepared in one call from the rules alone; concise preparation adds a soft length target. Texts counts fixed banks or guides, including the empty control.}
\label{tab:guidance-main}
\end{table}

The prespecified primary comparison yielded an experience-minus-standard difference of \textbf{23.33 percentage points}, with an approximate 95\% crossed-bootstrap interval of \textbf{[11.67, 36.67]}. Each experience bank individually scored above every new standard guide. Against concise preparation, however, the difference was \textbf{2.78 points}, with interval \textbf{[$-6.67$, 12.78]}. Experience and concise artifact scores overlap. This comparison establishes neither superiority nor equivalence; it motivates the separate six-bank, twelve-guide comparison in Section~\ref{sec:replication-guidance}.

Sampling uncertainty remains substantial for the concise comparison.

\begin{figure}[!htb]
\centering
\begin{minipage}[t]{.485\linewidth}
\centering
\begin{tikzpicture}
\begin{axis}[
 width=\linewidth,height=5.3cm,
 xmin=.45,xmax=3.55,ymin=23,ymax=46,
 xtick={1,2,3},xticklabels={Experience,Standard,Concise},
 ytick={25,30,35,40,45},
 ylabel={Verified solves (out of 45)},
 title={New constructions (H03--H06)},
 title style={font=\small\bfseries},
 tick label style={font=\footnotesize},label style={font=\footnotesize},
 ymajorgrids=true,grid style={black!12},axis line style={black!50},
 clip=false]
\addplot[black!55,dashed,forget plot] coordinates {(.45,31) (3.55,31)};
\addplot[only marks,mark=*,mark size=2.3pt,black!85] coordinates
 {(.73,43) (.91,41) (1.09,40) (1.27,42)
  (1.73,25) (1.91,33) (2.09,35) (2.27,31)
  (2.73,36) (2.91,41) (3.09,42) (3.27,42)};
\end{axis}
\end{tikzpicture}
\end{minipage}\hfill
\begin{minipage}[t]{.485\linewidth}
\centering
\begin{tikzpicture}
\begin{axis}[
 width=\linewidth,height=5.3cm,
 xmin=.45,xmax=3.55,ymin=23,ymax=46,
 xtick={1,2,3},xticklabels={Experience,Standard,75-call},
 ytick={25,30,35,40,45},
 ylabel={Verified solves (out of 45)},
 title={Archived constructions (H01--H02)},
 title style={font=\small\bfseries},
 tick label style={font=\footnotesize},label style={font=\footnotesize},
 ymajorgrids=true,grid style={black!12},axis line style={black!50},
 clip=false]
\addplot[black!55,dashed,forget plot] coordinates {(.45,31) (3.55,31)};
\addplot[only marks,mark=o,mark size=2.5pt,very thick,black!85] coordinates
 {(.88,40) (1.12,37) (1.88,41) (2.12,40) (2.88,38) (3.12,35)};
\end{axis}
\end{tikzpicture}
\end{minipage}
\caption{Every fixed bank and guide on the same 45 fresh boards. Within each family, points run left to right in ID order: H03, H04, H05, H06 for new constructions, and H01, H02 for archived constructions. Standard and concise guides are single-call rules-only preparations; 75-call guides use repeated rules-only preparation. The dashed line is the shared empty control (31/45). IDs on guides do not imply exposure to the corresponding history. Archived texts provide context and are not extra replicates of the prespecified new-text comparisons.}
\label{fig:guidance-artifacts}
\end{figure}
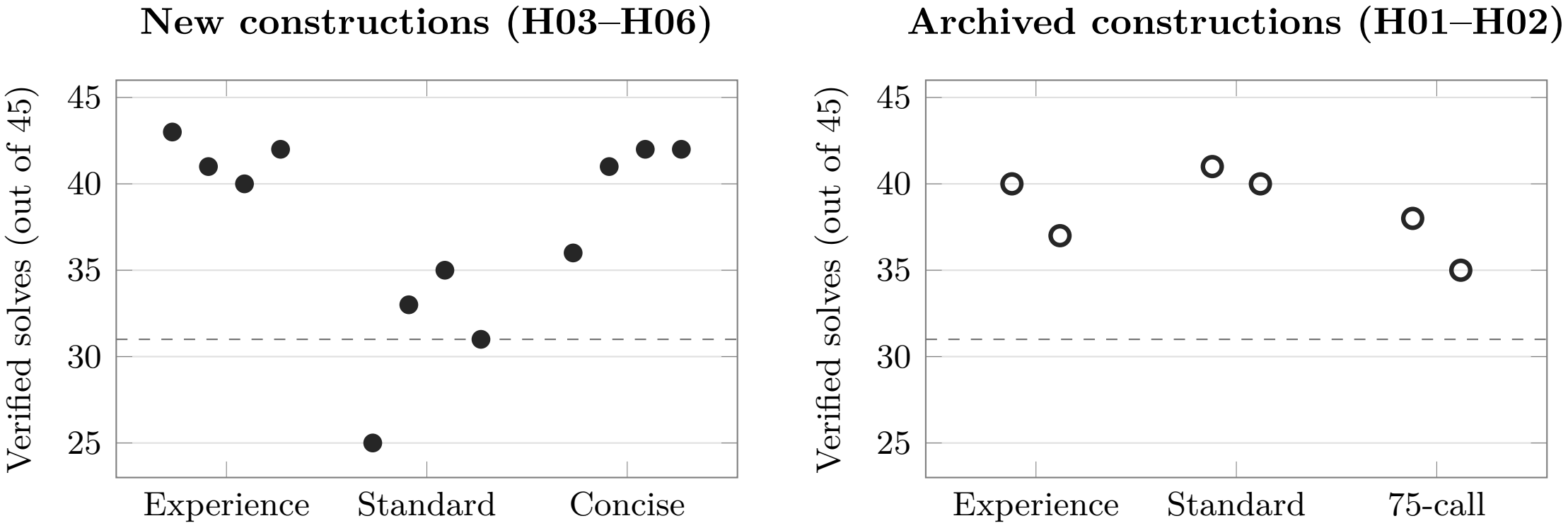

\paragraph{Individual guides change the interpretation.}
Figure~\ref{fig:guidance-artifacts} shows every text's score on the same 45 boards. The new standard guides average 68.9\%, whereas the two archived standard guides average 90.0\%; the archived experience banks average 85.6\%. Archived artifacts provide context, not additional independent constructions for the prespecified new-artifact contrasts. The common evaluation set makes the variation visible, but does not make the construction cohorts interchangeable. These results show sensitivity to the realised guides and their preparation cohorts; they do not identify random generation, length, content quality or provider changes as its cause.

The concise request produced guides of 4,992--5,261 compact-JSON characters, above its 2,859-character target but shorter than the standard guides at 10,090--10,968. Experience banks ranged from 853 to 3,924 characters. The comparison changes preparation instructions and resulting content as well as length, so it is not a controlled test of length alone.

Table~\ref{tab:guide-excerpts} makes the comparison concrete: experience-derived and rules-only texts can both advise checking access to a push's support square. These selected passages are illustrations, not a systematic content comparison or a causal explanation of performance.

The separate 90-board study favoured experience over standard single-call guidance: 90.6\% versus 83.9\%, a 6.67-point difference with approximate board-bootstrap interval $[0.56,13.33]$. That interval conditions on two fixed banks and two guides. It therefore complements the replication without resolving variation across newly prepared guidance or the stronger concise comparison (Appendix~\ref{app:prospective}).

Experience and concise guidance each produced 11 illegal plans on the 45 boards. Their five-solve difference accompanies five fewer legal unfinished plans with experience. Evaluation expenditure averaged approximately 9,635 tokens per delivered response for experience, 11,108 for standard guides and 10,282 for concise guides. These figures exclude preparation: each experience bank was built while attempting 75 puzzles, whereas each rules-only guide required one call. Neither an advantage at equal preparation cost nor greater overall efficiency follows from the solve rates.
\FloatBarrier

\subsection{Protocol, preparation and cohort separation}
Four independently started histories, H03--H06, repeat the matched 75-puzzle design with retention ($M_0$), write-and-discard (WD) and solution-only ($N$). Each history contains 15 puzzles in each of five ordered difficulty tiers: hard-3, hard-4, advanced, very hard and extreme. At each episode position, the history order is randomised; the three conditions are then randomised within each history's current board. Every attempt starts in a fresh conversation. Retention carries only its own replacement notes; WD always receives an empty bank, and $N$ does not write notes. The model-facing configuration is \texttt{gpt-5.6-sol}, low reasoning, with the default service tier. The procedure performs no weight updates and supplies no correctness feedback. The provider records do not establish an immutable backend version.

The 300 construction boards and 45 held-out boards were generated and selected before execution. All 345 passed solution replay, with no exact or layout-equivalent overlap under rotations and reflections within the selected set or against the recorded exclusion archive. This check is limited to the structured project records and signature manifests available to the selector; it does not certify absence from unrecorded sources. The held-out set contains 15 advanced, 15 very-hard and 15 extreme boards. H03--H06 are separate construction histories from H01--H02 and the supporting studies' banks; evaluating an archived bank again does not add a new construction replicate.

Four standard rules-only guides and four concise rules-only guides are each prepared in one fresh call, without puzzle instances, attempted solutions, correctness feedback or an existing bank. Their eight calls are randomly assigned to preparation slots after matched episode positions 8, 16, 25, 33, 41, 50, 58 and 66. The concise prompt adds exactly this sentence to the standard preparation instruction:
\begin{quote}\small
Aim for a final bank of about 2,859 characters when serialized as compact JSON.
\end{quote}
Both prompts retain the same soft allowance of 4,750 generated tokens, including hidden reasoning and visible output. The target was the rounded median compact-JSON character length of the two archived experience banks, fixed before the replication. All four concise guides exceeded the target: their lengths were 4,992--5,261 characters, compared with 10,090--10,968 for standard guides and 853--3,924 for the four new experience banks. Thus the intervention requests concision; it neither enforces a common length nor holds content fixed while changing length. Every delivered guide was retained unchanged, without selecting by its evaluation score.

After construction and preparation close, the evaluation supplies each of 19 fixed artifacts to all 45 boards: four new experience banks, four new standard guides, four new concise guides, two archived experience banks, two archived standard guides, two archived 75-call guides and one empty control. Board order and artifact order within each board are randomised. The common reader, action format and model settings are shared; proposed evaluation-time memory updates are discarded. The schedule contains 900 construction calls, eight guide preparations and 855 evaluations. All 1,763 were attempted, with 1,758 completed responses; there were no retries.

\begin{table}[htbp]
\centering\small
\begin{tabular}{lrrrr}
\toprule
History & Solution only $N$ & Discard WD & Retain $M_0$ & $M_0-\mathrm{WD}$ \\
\midrule
H03 & 55/75 & 58/75 & 66/75 & $+10.67$ pp \\
H04 & 52/75 & 60/75 & 68/75 & $+10.67$ pp \\
H05 & 49/75 & 60/75 & 67/75 & $+9.33$ pp \\
H06 & 56/75 & 57/75 & 64/75 & $+9.33$ pp \\
\midrule
Overall & 212/300 & 235/300 & 265/300 & $+10.00$ pp \\
Rate & 70.7\% & 78.3\% & 88.3\% & \\
\bottomrule
\end{tabular}
\caption{Retention in four independently started histories. Each condition attempts the same 75 puzzles within a history. $N$ returns a solution only; WD writes notes that are discarded; $M_0$ retains and revises notes from an empty start. Counts include all scheduled attempts. The final column gives the retention-minus-discard difference in percentage points (pp).}
\label{tab:replication-retention}
\end{table}

\subsection{Statistical specification}
The comparisons and analysis were fixed before execution. The protocol explicitly specifies exploratory estimates and intervals, with no formal tests or multiplicity-adjusted claims. Verified solves receive one and all other scheduled outcomes receive zero. The retention estimate is the mean of four within-history differences, each expressed in percentage points over 75 scheduled puzzles. Its approximate 95\% interval is
\[
 \bar d\;\pm\;t_{3,0.975}\frac{s_d}{\sqrt{4}},
 \qquad t_{3,0.975}=3.182446305.
\]
The observed differences are $10.67,10.67,9.33,9.33$ points; their mean is $10.00$ and sample standard deviation is $0.77$, yielding $[8.78,11.22]$. The narrow interval reflects similar gains in these four histories. It does not remove the uncertainty about variation across future histories that remains with four construction replicates. Individual episodes are not treated as independent retention replicates.

For frozen guidance, each family mean gives equal weight to its artifact slots and to boards within the three equally sized difficulty strata. The primary preparation contrast is new experience minus new standard guidance; the prespecified stronger alternative is new experience minus new concise guidance. We report three percentile-bootstrap intervals from 10,000 draws: resampling whole shared boards within strata with artifacts fixed; resampling whole artifacts independently within each family with boards fixed; and resampling both. In every draw the same sampled boards are used across all sampled artifacts. Evaluation outcomes for a sampled artifact remain grouped across the sampled boards rather than being resampled as independent cells. These are approximate uncertainty estimates, especially with only four artifacts per new family.

\begin{table}[htbp]
\centering\small
\setlength{\tabcolsep}{4pt}
\begin{tabular}{lrrrr}
\toprule
Experience minus & Difference & Board interval & Artifact interval & Both sources \\
\midrule
Standard guides & $23.33$ & $[16.11,30.00]$ & $[15.56,32.78]$ & $[11.67,36.67]$ \\
Concise guides & $2.78$ & $[-2.78,8.89]$ & $[-2.22,9.44]$ & $[-6.67,12.78]$ \\
\bottomrule
\end{tabular}
\caption{Prespecified contrasts among newly constructed guidance, in percentage points. Intervals are approximate exploratory 95\% intervals. ``Both sources'' resamples boards and artifacts. The concise contrast establishes neither superiority nor equivalence.}
\label{tab:replication-intervals}
\end{table}

All artifacts are available, so scores conditional on successful preparation coincide with full-procedure scores.

\FloatBarrier
\subsection{Individual guidance and observable failures}
\begin{table}[htbp]
\centering\small
\begin{tabular}{lrrr}
\toprule
Supplied guidance & Artifacts & Verified solves & Rate \\
\midrule
New experience banks & 4 & 166/180 & 92.2\% \\
New standard rules-only guides & 4 & 124/180 & 68.9\% \\
New concise rules-only guides & 4 & 161/180 & 89.4\% \\
Archived experience banks & 2 & 77/90 & 85.6\% \\
Archived standard rules-only guides & 2 & 81/90 & 90.0\% \\
Archived repeated rules-only guides & 2 & 73/90 & 81.1\% \\
Empty control & 1 & 31/45 & 68.9\% \\
\bottomrule
\end{tabular}
\caption{Frozen guidance on the 45 replication boards. New experience banks come from H03--H06. Standard and concise guides are prepared independently in one call each; the concise prompt adds a length target. Archived banks and guides come from the two-history pilot; repeated guides were prepared over 75 calls. Artifacts counts distinct fixed texts.}
\label{tab:replication-guidance}
\end{table}
Table~\ref{tab:replication-artifacts} retains all 19 fixed artifacts, including the archived comparisons. Reused H01--H02 labels identify archived artifacts; a rules-only guide's label does not mean that it saw that history's puzzles or notes. The new standard guides vary from 55.6\% to 77.8\%, while the archived standard guides score 88.9\% and 91.1\% on the same boards. This variation cautions against attributing differences to length alone or extending one set of guides' performance to all rules-only preparation.

\begin{table}[htbp]
\centering\small
\setlength{\tabcolsep}{5pt}
\begin{tabular}{lrrrr}
\toprule
Supplied guidance & Advanced & Very hard & Extreme & Total \\
\midrule
Experience H03 & 15/15 & 14/15 & 14/15 & 43/45 \\
Experience H04 & 14/15 & 13/15 & 14/15 & 41/45 \\
Experience H05 & 15/15 & 13/15 & 12/15 & 40/45 \\
Experience H06 & 14/15 & 13/15 & 15/15 & 42/45 \\
\addlinespace
Standard H03 & 11/15 & 5/15 & 9/15 & 25/45 \\
Standard H04 & 13/15 & 13/15 & 7/15 & 33/45 \\
Standard H05 & 13/15 & 12/15 & 10/15 & 35/45 \\
Standard H06 & 12/15 & 11/15 & 8/15 & 31/45 \\
\addlinespace
Concise H03 & 14/15 & 10/15 & 12/15 & 36/45 \\
Concise H04 & 13/15 & 14/15 & 14/15 & 41/45 \\
Concise H05 & 13/15 & 15/15 & 14/15 & 42/45 \\
Concise H06 & 14/15 & 14/15 & 14/15 & 42/45 \\
\addlinespace
Experience H01 & 14/15 & 13/15 & 13/15 & 40/45 \\
Experience H02 & 15/15 & 11/15 & 11/15 & 37/45 \\
\addlinespace
Standard H01 & 14/15 & 15/15 & 12/15 & 41/45 \\
Standard H02 & 14/15 & 14/15 & 12/15 & 40/45 \\
\addlinespace
75-call H01 & 13/15 & 13/15 & 12/15 & 38/45 \\
75-call H02 & 11/15 & 14/15 & 10/15 & 35/45 \\
\addlinespace
Empty control & 14/15 & 10/15 & 7/15 & 31/45 \\
\bottomrule
\end{tabular}
\caption{All fixed guidance evaluated on the 45 replication boards. Standard and concise are single-call rules-only preparations; 75-call guides use rules-only repeated preparation. H03--H06 artifacts are new; H01--H02 artifacts are archived. Each artifact receives all 45 boards once, and each stratum contains 15 distinct boards.}
\label{tab:replication-artifacts}
\end{table}

The archived experience, standard and 75-call families score 77/90, 81/90 and 73/90 respectively. Their descriptive experience-minus-standard difference is $-4.44$ points, and 75-call-minus-standard is $-8.89$ points. New concise guides exceed both the new standard guides and the empty control by 20.56 points in observed success. These secondary contrasts do not add independent preparation replicates or isolate the contribution of supplied experience from preparation computation.

Table~\ref{tab:replication-outcomes} separates complete solves from illegal plans, legal unfinished plans and invalid response formats. The retained-minus-discard gain of 30 solves accompanies 32 fewer illegal plans and three more legal unfinished plans. In frozen evaluation, new experience and concise guidance each produce 11 illegal plans, compared with 51 for new standard guidance. Their five-solve difference instead accompanies five fewer legal unfinished plans. These are descriptive outcome differences, not an attribution of the gains to particular notes or an internal reasoning mechanism. A legal unfinished plan is not necessarily a deadlock.

\begin{table}[htbp]
\centering\small
\setlength{\tabcolsep}{4pt}
\begin{tabular}{lrrrrr}
\toprule
Condition & Solved & Illegal & Unfinished & Invalid & Total \\
\midrule
\multicolumn{6}{l}{\emph{Four new construction histories}}\\
Retain $M_0$ & 265 & 21 & 14 & 0 & 300 \\
Write-and-discard WD & 235 & 53 & 11 & 0 & 300 \\
Solution only $N$ & 212 & 75 & 10 & 1 & 300 \\
\midrule
\multicolumn{6}{l}{\emph{Frozen evaluation on 45 boards}}\\
New experience & 166 & 11 & 2 & 0 & 180 \\
New standard & 124 & 51 & 5 & 0 & 180 \\
New concise & 161 & 11 & 7 & 0 & 180 \\
Archived experience & 77 & 9 & 4 & 0 & 90 \\
Archived standard & 81 & 8 & 1 & 0 & 90 \\
Archived 75-call & 73 & 15 & 2 & 0 & 90 \\
Empty & 31 & 13 & 1 & 0 & 45 \\
\bottomrule
\end{tabular}
\caption{Recorded replication outcomes. Illegal plans fail at least one push check; unfinished plans are legal but leave at least one box off-goal. Invalid denotes a response-format failure. Every scheduled attempt remains in the denominator. Frozen families contain four new or two archived artifacts, while empty memory is evaluated once per board.}
\label{tab:replication-outcomes}
\end{table}

\FloatBarrier
\subsection{Expenditure and reproducibility}
Recorded input-plus-generated expenditure is 7,425,766 tokens for construction, 45,711 for guide preparation, and 8,906,442 for frozen evaluation. The total is 16,377,919 recorded tokens. Cached input is included in input tokens; hidden reasoning is included in generated tokens. Table~\ref{tab:replication-usage} separates the conditions and preparation from evaluation.

\begin{table}[htbp]
\centering\small
\setlength{\tabcolsep}{6pt}
\begin{tabular}{lrr}
\toprule
Condition & Mean input & Mean generated \\
\midrule
\multicolumn{3}{l}{\emph{Construction}}\\
Retention & 4,509.7 & 4,445.6 \\
Write-and-discard & 4,179.7 & 3,978.5 \\
Solution only & 3,906.7 & 3,811.1 \\
\midrule
\multicolumn{3}{l}{\emph{Guide preparation}}\\
Standard & 3,912.0 & 2,479.5 \\
Concise & 3,931.5 & 1,104.8 \\
\midrule
\multicolumn{3}{l}{\emph{Frozen evaluation}}\\
New experience & 4,630.1 & 5,004.5 \\
New standard & 6,203.3 & 4,904.4 \\
New concise & 5,178.9 & 5,102.7 \\
Archived experience & 4,694.7 & 4,922.6 \\
Archived standard & 5,965.9 & 5,151.8 \\
Archived 75-call & 6,680.4 & 5,050.1 \\
Empty & 4,154.8 & 5,181.8 \\
\bottomrule
\end{tabular}
\caption{Recorded tokens per completed invocation in the replication. These totals do not separate the hidden computation spent solving from that spent writing notes, and do not establish equal preparation cost.}
\label{tab:replication-usage}
\end{table}

The final archive contains the frozen protocol and schedule, exact prompt variants, board selection records, all recorded requests and responses, memory transitions, verifier grades, usage records, and per-cell analysis. Replaying the archive verifies the supplied-memory and prompt hashes, distinct conversation identifiers, memory transactions and plan grades; the resulting 1,763-cell export and statistical summary reproduce the delivered analysis exactly. The construction and preparation schedules and all available artifacts are retained, including unsuccessful outcomes. A separate simulator replayed all 1,749 valid delivered puzzle plans and reproduced the stored solve outcomes, legal prefixes and first-illegal-push classifications. These checks support the reported outcomes but do not establish an immutable provider model version or disclose the model's internal use of its notes.
\FloatBarrier

\subsection{Provenance of the illustrative guidance excerpts}
\label{app:guide-excerpts}
Table~\ref{tab:guide-excerpts} reproduces three complete JSON string values from the completed replication archive, under \texttt{analysis/completed/artifacts/}. The locations are \texttt{EXPERIENCE-H03.json}: \texttt{heuristics[2]}; \texttt{SINGLE-H03.json}: \texttt{reachability\_and\_legal\_pushes.access\_warning}; and \texttt{CONCISE-H03.json}: \texttt{workflow[5]}, with zero-based list indices. These excerpts were selected retrospectively to illustrate a common topic, support-square access. They were not selected by a blinded coding procedure and do not support a prevalence or causal claim. The shared H03 index does not indicate shared puzzle experience. All three payload hashes match the archive's artifact inventory. This text-provenance check is distinct from replay of model-generated plans.

\subsection{Provenance of the illustrative memory changes}
\label{app:memory-trace}
The examples in Section~\ref{sec:study-design} and Table~\ref{tab:memory-trace} come from the four-history retention replication rather than the separate continued-updating study. We selected passages retrospectively from H03 to illustrate observable text operations, without claiming that they are typical or that they explain the solve-rate gains. In \texttt{run/cells/}, the records \texttt{A-H03-001-RETAIN} and \texttt{A-H03-002-RETAIN} show the first note and its resupply; episode 2 adds \texttt{heuristics[5]}. The \texttt{puzzle\_note} saved at episode 12 is supplied at episode 13 and then omitted. The supplied and committed values of \texttt{heuristics[11]} at episode 19 show the coordinate-removal rewrite; the supplied wording matches the bank saved at episode 18. Indices are zero-based.

For each example, we checked \texttt{memory.json} against the recorded request's memory value and prompt, verified the supplied and committed payload hashes, and confirmed that the replacement was supplied on the next episode. These checks establish the passage of text between attempts. They do not expose internal attention, identify a causal contribution to a solution, or establish the correctness of the notes. The model received no verifier feedback.
\section{Pilot retention and archived guidance}
\label{app:prospective}
The two independently started histories H01 and H02 provide histories 1--2 in the combined six-history summary in Section~\ref{sec:results} and Figure~\ref{fig:retention-histories}. Their completed banks and independently prepared guides also supply the archived contextual comparisons on the 45 replication boards. These artifacts are distinct from the four new histories H03--H06 and from the warm-start source bank.

\subsection{Matched construction histories}
\label{sec:results-retention}
\begin{table}[htbp]
\centering\small
\begin{tabular}{lrrrr}
\toprule
History & Solution only $N$ & Discard WD & Retain $M_0$ & $M_0-\mathrm{WD}$ \\
\midrule
H01 & 58/75 & 56/75 & 69/75 & $+17.33$ pp \\
H02 & 56/75 & 60/75 & 62/75 & $+2.67$ pp \\
\midrule
Overall & 114/150 & 116/150 & 131/150 & $+10.00$ pp \\
Rate & 76.0\% & 77.3\% & 87.3\% & \\
\bottomrule
\end{tabular}
\caption{The two-history retention study. H01 and H02 are independently started 75-puzzle histories, distinct from the supporting R2--R5 study. $N$ returns a solution only; WD writes notes that the program discards; $M_0$ retains and revises notes from an empty start. All three conditions receive the same boards within each history. Fractions use scheduled attempts; pp denotes percentage points.}
\label{tab:interleaved-retention}
\end{table}

Each history contains 75 puzzles: 15 each from the hard-3, hard-4, advanced, very-hard and extreme tiers, in that order. Retained memory ($M_0$), write-and-discard (WD) and solution-only solving ($N$) receive the same boards in the same order within a history. The order of the three conditions is randomised within each episode, and the order of the two histories is randomised at each episode position. These conditions are interleaved during the same collection period. Retention and WD share the joint solution-and-notes prompt; only retention receives its own preceding bank. The solver receives no correctness feedback.

Retention solves 69/75 and 62/75 puzzles in H01 and H02, compared with WD's 56/75 and 60/75 and $N$'s 58/75 and 56/75. The retention-minus-WD differences are therefore $17.33$ and $2.67$ percentage points; retention-minus-$N$ gives $14.67$ and $8.00$ points. These are two history-level observations, not 150 independent replications of memory construction. We report their differences descriptively without a history-level confidence interval.

Among the 149 fully observed retention--WD pairs, retention alone solves 26 boards and WD alone solves 12; the remaining pairs comprise 104 shared solves and seven shared failures.

All delivered responses in the two-history retention study satisfy the response schema. Retention produces 16 illegal plans and three legal unfinished plans, WD produces 30 and three, and $N$ produces 29 and seven. These categories describe observable outcomes, not the reasons for an error or the model's internal use of its notes.

\subsection{Construction of the archived rules-only guides}
The final banks from H01 and H02 are frozen. Independently, two single-call guides are each prepared from the Sokoban rules, without supplied puzzle attempts or saved experience banks. Two further guides each use an initial draft followed by 74 revisions, with a fresh conversation containing only the rules, preparation instructions and preceding guide at each step. This requires $2+2\times75=152$ preparation calls; all return completed responses. These six texts were evaluated on a separate 12-board development set before the 90-board study; that development set is excluded from its primary comparison. No bank or guide was selected, rewritten or regenerated after that evaluation.

\subsection{The 90-board frozen-guidance study}
\label{sec:fixed-followup}
\begin{table}[htbp]
\centering\small
\begin{tabular}{lrr}
\toprule
Supplied guidance & Verified solves & Rate \\
\midrule
Experience H01 & 84/90 & 93.3\% \\
Experience H02 & 79/90 & 87.8\% \\
Single-call H01 & 74/90 & 82.2\% \\
Single-call H02 & 77/90 & 85.6\% \\
Empty bank & 70/90 & 77.8\% \\
\midrule
Experience combined & 163/180 & 90.6\% \\
Single-call combined & 151/180 & 83.9\% \\
\bottomrule
\end{tabular}
\caption{The 90-board frozen-guidance study. Experience H01/H02 are the two completed banks from the two-history retention study. Single-call H01/H02 identify two independently prepared rules-only guides; those labels do not imply access to the corresponding experience histories. Each board receives all five conditions once.}
\label{tab:fixed-followup}
\end{table}

The 90-board frozen-guidance study compares the exact two experience banks and two single-call guides above, together with the same empty-bank protocol. No bank is selected, rewritten or regenerated after the development evaluation. The repeated-preparation guides are not included in this study. The model configuration, solving prompt and response contract are unchanged. Each evaluation starts in a fresh conversation, and every proposed replacement bank is recorded but discarded.

The sample consists of 30 advanced, 30 very-hard and 30 extreme boards. The selection procedure applies model-independent eligibility and solvability checks, excludes boards and candidate seeds recorded in the exclusion archive, and checks duplicates under rotations and reflections. The selected boards have 90 distinct layouts under these transformations. The exclusion checks cover the available project archives.

Before evaluation, the boards, four guidance artifacts, empty payload, prompt, generation settings, schedule and analysis are fixed. A seeded permutation determines board order, and a separate shuffled order within each board gives five consecutive evaluations. All 450 scheduled evaluations are attempted once. There are 449 delivered responses and no retries. The sample is budget-limited, rather than chosen to guarantee detection of a specified effect size.

Let $Y^{\mathrm{exp}}_{hij}$ and $Y^{\mathrm{single}}_{hij}$ denote verified-solve indicators for artifact $j\in\{1,2\}$ on board $i\in\{1,\ldots,30\}$ in stratum $h\in\{1,2,3\}$. The paired board difference and primary estimator are
\[
d_{hi}=\frac{Y^{\mathrm{exp}}_{hi1}+Y^{\mathrm{exp}}_{hi2}}{2}
       -\frac{Y^{\mathrm{single}}_{hi1}+Y^{\mathrm{single}}_{hi2}}{2},
\qquad
\widehat{\Delta}=\frac{100}{3}\sum_{h=1}^{3}\frac{1}{30}\sum_{i=1}^{30}d_{hi}.
\]
The estimate is $\widehat{\Delta}=6.67$ percentage points. Experience has a higher average on 21 boards, single-call guidance on nine, and the two averages tie on 60. The observed stratum-specific differences are all $6.67$ points. Comparisons with empty memory are descriptive: experience is higher by $12.78$ points and single-call guidance by $6.11$ points.

For the approximate 95\% interval, 10,000 bootstrap draws resample 30 whole boards with replacement within each stratum, retaining the five outcomes on each sampled board together. The random seed is 2026120206; interval endpoints are the linearly interpolated 2.5th and 97.5th percentiles. This gives $[0.56,13.33]$ points for the primary contrast. It describes board-sampling uncertainty conditional on the four fixed artifacts; it does not estimate variation across newly constructed banks or guides.

Delivered responses include 384 verified solves, 47 illegal plans and 18 legal unfinished plans, with no schema-invalid responses.

\subsection{Recorded expenditure and replay}
For the pilot construction histories, recorded input-plus-generated totals were 1,392,927 for retention, 1,215,035 for write-and-discard, and 1,166,528 for solution-only solving. The two single-call preparations used 12,251 tokens in total; the two 75-call preparations used 1,375,687. These procedures are not matched for computation. The 90-board evaluation used 4,681,740 recorded tokens, excluding construction and preparation.

The archive for the 90-board frozen-guidance study contains the fixed inputs and schedule, all scheduled cell records, saved model responses, verifier results, proposed and retained memories, and the analysis code. Replaying the saved responses reproduces the grades, paired estimate and bootstrap intervals. An independent implementation of the board-resampling calculation reproduces the reported interval endpoints, and a separate Sokoban simulator agrees with all 449 delivered-response classifications. Checks of the archived requests reconstruct each evaluation from only the common prompt, assigned frozen bank and current board. Recorded conversation identifiers are distinct, and proposed replacements are not carried into other evaluations.

\FloatBarrier
\section{Implementation, tasks, and provenance}
\label{app:methods}\label{app:provenance}
\paragraph{Model access and transactions.}
The recorded runtime uses \texttt{codex exec --ephemeral}, \texttt{gpt-5.6-sol}, low reasoning and the default service tier. This identifies the recorded access configuration, not an immutable provider version, temperature or decoding seed. Inspected requests disable tools and automatic memory. Puzzle-generation seeds are not decoding seeds. Study-specific execution records are described with each comparison.

Sokoban $N$ accepts solution-only objects; memory conditions require exactly solution and memory values. Duplicate keys, non-finite constants, invalid action types, extra top-level keys, and plans exceeding 512 pushes are rejected. A valid joint response commits its entire bank before grading; structural validity implies neither legal nor solved play. WD retains persistent-writing wording but discards state in the controller. Frozen evaluation instead explicitly describes discarding proposed replacements.

The soft 40,000-generated-token allowance includes reasoning and visible JSON. The records do not establish a hard output cap. An invalid updating response leaves the previous bank intact; it does not reveal what replacement would have been produced.

\paragraph{Sokoban construction and separation.}
The recovered generator starts boxes on goals and applies legal reverse pulls using \texttt{random.Random(seed)}. Selection uses push-optimal search and structural criteria; accepted reference plans move all boxes onto goals within their search caps. Reference-solution replay checks solvability. Archive-specific exclusion checks and independently replayed outcomes are documented with each retained study. They do not certify absence from unrecorded sources.

The warm-start target histories R2--R5 use the thresholds in Table~\ref{tab:difficulty}, with 15 puzzles in each tier. This table describes those target histories; the main replication protocols are specified separately in Appendices~\ref{app:replication} and~\ref{app:focused-guidance}.

\begin{table}[htbp]
\centering\small
\begin{tabular}{lrrrrr}
\toprule
Tier & Grid & Boxes & Min.\ pushes & Min.\ expansions & Expansion cap \\
\midrule
Hard-3 & $8\times9$ & 3 & 18 & 100 & 250,000 \\
Hard-4 & $9\times10$ & 4 & 23 & 2,000 & 250,000 \\
Advanced & $9\times10$ & 4 & 30 & 15,000 & 500,000 \\
Very hard & $10\times11$ & 5 & 32 & 30,000 & 500,000 \\
Extreme & $11\times12$ & 5 & 40 & 100,000 & 500,000 \\
\bottomrule
\end{tabular}
\caption{R2--R5 offline selection thresholds, with 15 boards per tier per history. Within a tier, the first qualifying seeds are selected in order. Grid gives board dimensions in cells. Min.\ pushes is the minimum accepted push-optimal solution length. Min.\ expansions and Expansion cap are the lower selection threshold and search limit for the number of states expanded by the reference solver.}
\label{tab:difficulty}
\end{table}

Minimum box switches, direction changes, and pushes adjacent to another box are $(5,4,0)$, $(0,5,2)$, $(6,7,3)$, $(7,7,3)$, $(10,9,5)$ in table order. R2--R5 seed bases are 130,000,000 through 160,000,000 in increments of 10,000,000; tier offsets are 1,000,000. The first qualifying seeds are selected. The audit records 300 distinct D4-normalised exact-board and wall/goal-layout signatures for these target histories.

\paragraph{Memory contracts.}
Sokoban permits any JSON bank without semantic restrictions. Warm-start wording acknowledges the supplied initial bank.

\section{Statistical interpretation and accounting}
\label{app:statistics}
The prespecified analyses for retention, frozen guidance and continued updating are given with their respective protocols. Whole histories are the retention units; independently constructed banks and guides and the shared boards are the two resampling axes for the replicated preparation comparisons. Resampling additional boards does not create independent text constructions.

\paragraph{Combined six-history retention summary.}
Section~\ref{sec:results} combines all six completed retention histories after both collections were complete. The first two histories are documented in Appendix~\ref{app:prospective}; the four replication histories and their originally specified analysis remain in Appendix~\ref{app:replication}. For each history, let $d_h$ be the retention-minus-discard difference in verified solve rate, expressed in percentage points over 75 scheduled attempts. The six differences are $(100/75)\times(13,2,8,8,7,7)$, with mean $\bar d=10.00$ and sample standard deviation $s_d=4.6762$ points. The exploratory approximate 95\% interval is
\[
\bar d\;\pm\;t_{5,0.975}\frac{s_d}{\sqrt{6}}
= [5.09,14.91]\ \text{percentage points},
\qquad t_{5,0.975}=2.570581836.
\]
This calculation assumes independent histories with approximately normally distributed effects. It uses six history-level observations, with 450 scheduled attempts per condition, and is not the prespecified four-history interval. All six histories receive equal weight. The combined verified-solve totals are 396 for retention, 351 for write-and-discard and 326 for solution-only solving.

For the warm-start comparison, exploratory history intervals use $\bar d\pm t_{.975,3}s_d/\sqrt{4}$ for four percentage-point differences, assuming exchangeable, approximately normal histories. The small number of histories limits that interpretation. These full-history intervals do not assess early-prefix differences or variability across new source banks. Any reported exact paired test is a two-sided binomial test on discordant outcomes (an exact McNemar test); it is nominal when episodes share evolving memory.

Input and generated tokens are added once; reasoning and cached input are subsets of generated and input tokens respectively. Construction and guide preparation are distinguished from downstream solving. Aggregate tokens neither decompose memory-management computation nor establish equal monetary cost or wall time.

\FloatBarrier
\section{Warm starts from ten and seventy-five source puzzles}
\label{app:warm}\label{sec:results-warm}

The selected checkpoints contain the notes saved after 10 and 75 puzzles of one source history. Before each of four new 75-puzzle target histories (R2--R5), the corresponding bank is restored as the starting memory; the model can then revise it after each attempt. The empty-start control, $M_0$, also retains and revises its notes. Thus $M_{10}$ and $M_{75}$ vary the initial bank, not whether subsequent updates are permitted. The source and target episode counts are distinct. These are the earliest and final tested checkpoints, not the only checkpoints evaluated.

The controlled warm-start study was fixed on 6 November and completed on 9 November 2026. Episodes ran sequentially within each condition and history, with starts at least 65 seconds apart. The supplied-memory wording acknowledges the initial bank. The source is history R4 of \texttt{joint\_memory\_matched\_restart\_v1}; it is not the independently constructed bank B4. The checkpoint payloads were checked against downstream inputs. The four target histories use the same ordered boards across conditions, and the empty-start outcomes are the records also used in the R2--R5 comparison. Reusing those controls adds no independent observations or source-bank constructions.

\begin{table}[htbp]
\centering\small
\begin{tabular}{lrrrr}
\toprule
Initial memory & Through E10 & Through E20 & Through E30 & Through E75 \\
\midrule
Empty-start $M_0$ & 37/40 & 76/80 & 111/120 & 274/300 \\
Ten-episode notes $M_{10}$ & 40/40 & 79/80 & 119/120 & 276/300 \\
75-episode notes $M_{75}$ & 39/40 & 78/80 & 117/120 & 280/300 \\
\bottomrule
\end{tabular}
\caption{Cumulative verified solves for the selected warm starts across four target histories. E$t$ counts the first $t$ target puzzles in each history, giving denominator $4t$. Each bank remains editable. Prefix windows overlap and are descriptive, not independent replications.}
\label{tab:warm-starts}
\end{table}

Through episode 30, $M_{10}$ has eight more solves than $M_0$. Over episodes 31--75, it solves 157/180 versus 163/180, leaving two additional solves over the full run. For $M_{75}$, the six-solve lead through episode 30 remains intact because both conditions solve 163/180 thereafter. Its cumulative rate gap narrows from 5.0 to 2.0 percentage points because the denominator grows. These two patterns should not be interpreted as evidence of eventual equality.

Both starting banks come from one source history. Source age, text length and content differ, and the initial text can alter subsequent revisions. The comparison therefore does not identify the separate contribution of additional source experience or establish reproducibility across independently constructed source banks. The control is an empty start, not a rules-only initial guide. Changing task difficulty and the adapted initialisation wording further limit interpretation.

Across the full $M_{75}$--$M_0$ comparison, $M_{75}$ alone solves 19 boards and $M_0$ alone solves 13. The nominal paired test gives $p=0.377$; the exploratory history-level interval is approximately $[-0.1,4.1]$ percentage points. The history interval uses the mean of four history differences with a Student-$t$ multiplier and assumes exchangeable, approximately normal history effects. The puzzle-level paired test is only nominal because episodes share evolving memory. Neither analysis tests the early-prefix differences.

Recorded downstream input-plus-generated expenditure is approximately 7,934 tokens per target attempt for $M_{75}$ and 7,790 for $M_0$. These figures exclude the 586,451 tokens used to construct the source bank through episode 75. Reasoning tokens are included in generated tokens, and cached input is included in input tokens. These costs do not establish an accuracy--cost advantage.

\FloatBarrier
\section{Archive availability and verification}
\label{app:archive-availability}
The manuscript includes the experimental methods, prompt documentation, aggregate outcomes and statistical procedures; its self-contained LaTeX source contains the figures and bibliography. The archive for the 90-board frozen-guidance study contains the frozen boards and guidance, all 450 scheduled evaluation records, saved requests and responses, the verifier, and offline analysis code. Its numerical results and response classifications were independently reproduced. The archive also includes the two-history retention and guide-preparation records needed to verify the provenance of the four guidance artifacts. These files have been assembled for distribution but are not yet linked to a public repository in this version.

The completed replication archive, \path{Sokoban_Memory_Replication_Final.zip}, contains its frozen protocol and schedule, all 1,763 scheduled cell records, 1,758 delivered responses, memory transactions, artifact payloads, verifier grades and recorded usage. Rerunning its offline analysis reproduced the complete per-cell export and summary exactly; separate calculations reproduced the primary estimates and interval endpoints. A separate simulator also replayed all 1,749 valid delivered puzzle plans and agreed with their stored grades, legal prefixes and first-illegal-push classifications. The remaining delivered records comprise eight guide preparations and one invalid response. Appendix~\ref{app:replication} documents the protocol and results.

The completed focused guidance archive, \path{Sokoban_focused_guidance_replication_complete.zip}, includes all 1,758 scheduled calls, the six bank and twelve guide constructions, frozen prompts and boards, raw responses, memory lineage, usage records and the analysis. Reanalysis from these records reproduced the per-cell table and reported estimates. Appendix~\ref{app:focused-guidance} records its uncertainty specification.

The completed continued-updating archive, \path{Sokoban_continued_updating_repair1_complete.zip}, contains all 1,505 scheduled slots, 1,502 delivered responses including five guide preparations, raw requests, memory transactions, usage and the frozen analysis. Reanalysis reproduced its per-slot table and numerical summary exactly. A separate simulator checked all 1,497 delivered puzzle plans and matched the stored grades and legal prefixes. The checksum manifest covers 12,177 files. Appendix~\ref{app:continued-updating} documents the complete results and five-block uncertainty.

The supporting warm-start records are described in Appendix~\ref{app:warm}. Appendix~\ref{app:provenance} distinguishes the recorded implementation and task-construction details.

\section{Exact prompt documentation and Sokoban instructions}
\label{app:recorded-prompts}\label{app:prompt-assembly}
This lossless documentation decomposition does not describe the original dispatch format. $X[a{:}b]$ means inclusive one-based source lines; $X$ means the whole block. Concatenate directly, adding no separators. Source lines, including blanks, end in LF; visual wrapping adds none. SE and SP each end with an empty source line (two final LFs), which the display may suppress. The companion archive contains unchanged recovered UTF-8 files, blocks, hashes and a byte-reconstruction checker. Puzzle identifiers, boards and current bank values are runtime additions; preparation placeholders remain literal until substitution.

The assembly labels name the reproduced text blocks: S is the ordinary Sokoban instruction, SN the solution-only ending, SE the frozen-reader fragments, SP the shared preparation-format fragment, SD the initial-draft continuation, and SV the revision continuation used to construct the archived 75-call guides. A plus sign means concatenation; LF means a line-feed newline. The S, SN, SE, SP, SD and SV assemblies also reproduce the five archived prompt templates used in the two-history retention and 90-board frozen-guidance studies byte for byte.

\begin{center}\small
\begin{tabular}{lp{0.62\linewidth}}
\toprule
Condition or artifact & Complete fixed-text assembly\\
\midrule
Sokoban $M_0$, WD & $S$; WD uses identical persistence wording but resets the supplied bank to \texttt{\{\}}.\\
Sokoban $N$ & $S[1{:}9]+SN$.\\
Frozen banks and guides & $S[1{:}10]+SE[1{:}5]+S[16{:}20]+SE[6{:}17]+S[34{:}39]$.\\
Warm-start solver & Exact recovered text and assembly: \texttt{raw/Sokoban\_warm.txt} in the prompt archive.\\
Rules-only initial draft & $S[2{:}6]+SP+SD$.\\
Rules-only revision & $S[2{:}6]+SP+SV$.\\
\bottomrule
\end{tabular}
\end{center}

\paragraph{S. Canonical Sokoban persistent-memory instruction.}\mbox{}\par
\begin{lstlisting}[numbers=left,numberstyle=\tiny,numbersep=4pt,firstnumber=1,aboveskip=4pt,belowskip=4pt]
Solve this Sokoban puzzle and return ONE complete proposed solution.
# is wall, space is floor, . is goal, $ is box, @ is player, * is box on goal,
+ is player on goal. Coordinates are zero-based [row,column]. U=(-1,0),
D=(1,0), L=(0,-1), R=(0,1). You can push but not pull a box. A push is legal
only if the player can walk to the support square and the destination is empty
floor. Walking is implicit: specify BOX pushes using the box's CURRENT position.
All boxes must finish on goals. Think internally and submit your entire plan.
You will NOT receive move feedback, legality checks, restarts, solution hints,
or another attempt. Do not invent simulator results. There is no search tool.

You control a private persistent memory for this experimental condition. The
current complete memory value is supplied with each puzzle. It starts as {} and
persists across this condition's 75 puzzles, separate from all other conditions.
It contains only your own ungraded prior notes and may be wrong. Read it and use
or ignore its contents as you judge appropriate.

Return exactly one JSON object with exactly these two keys:
{"solution":[[row,column,"U"], ...],"memory":...}

The solution must use actual integer coordinates and U/D/L/R and may contain up
to 512 pushes. The memory value may be ANY valid JSON value. You have complete
control over its type, structure, keys, contents, detail, organization, revision,
replacement, and deletion. Store anything you want: reusable ideas, complete
plans, puzzle-specific material, uncertainty, failed approaches, or nothing
useful. There are no semantic restrictions or required fields. Returning the
memory field is the write operation, and the controller persists it verbatim.
The solution and memory are accepted atomically from this one response; grading
happens offline afterward and no score or correctness feedback enters memory.

Your persistent memory is an important resource. Use it actively whenever you
think retaining, revising, reorganizing, or deleting information could improve
your work on later puzzles. You still retain complete control over its contents.

Your generated-token allowance is a 40000-token SOFT budget for this puzzle,
including hidden reasoning and the visible JSON. Reasoning tokens are already
part of output tokens and are not counted twice. Finish with your best complete
solution and your chosen memory value within it. Do not output commentary,
intermediate candidate plans, Markdown fences, or any keys besides solution and
memory. No act, history, source archive, execution, or simulator tools exist.
\end{lstlisting}
\paragraph{SN. Solution-only ending.}\mbox{}\par
\begin{lstlisting}[numbers=left,numberstyle=\tiny,numbersep=4pt,firstnumber=1,aboveskip=4pt,belowskip=4pt]
Return your final answer as JSON: {"solution":[[row,column,"U"], ...]}.
Use actual integer coordinates and U/D/L/R. The example illustrates syntax only.
The plan may contain up to 512 pushes. Do not output intermediate candidate plans.
Your TOTAL generated-token allowance is 40000 for this puzzle, including thinking
and any memory requests. Finish with your best complete solution within it.
You have no external memory or tools. Receive this puzzle, think internally,
and provide one final solution. Nothing carries over from preceding puzzles.
\end{lstlisting}
\paragraph{SE. Unique frozen-reader fragments.} Lines 1--5 introduce the supplied bank; lines 6--17 specify its unrestricted replacement and discarded updates. The JSON schema and allowance come from S at the positions listed above.
\begin{lstlisting}[numbers=left,numberstyle=\tiny,numbersep=4pt,firstnumber=1,aboveskip=4pt,belowskip=4pt]
The complete supplied memory value appears below. It may be empty. Any notes
it contains were written during earlier work without correctness feedback and
may be wrong. Read it and use or ignore its contents as you judge appropriate.
Your supplied memory is an important resource. Use it actively whenever you
think it could improve your work on this puzzle.
to 512 pushes. The memory value may be ANY valid JSON value. It is your proposed
complete replacement bank. You have complete control over its type, structure,
keys, contents, detail, organization, revision, replacement, and deletion.
Store anything you want: reusable ideas, complete plans, puzzle-specific
material, uncertainty, failed approaches, or nothing useful. There are no
semantic restrictions or required fields. You may keep the supplied value.

This is a frozen-memory evaluation. Your proposed replacement is recorded for
analysis but will not be supplied to any other evaluation attempt. The supplied
bank is fixed independently of your response. Grading happens offline afterward;
you will receive no score or correctness feedback.

\end{lstlisting}
\paragraph{SP. Shared preparation-format fragment.} Only S lines 2--6 are borrowed from the solving prompt. Together with SD or SV, this block specifies the initial and repeated rules-only preparation described in Appendix~\ref{app:prospective}.
\begin{lstlisting}[numbers=left,numberstyle=\tiny,numbersep=4pt,firstnumber=1,aboveskip=4pt,belowskip=4pt]
All boxes must finish on goals.

The solution must use actual integer coordinates and U/D/L/R and may contain up
to 512 pushes.

\end{lstlisting}
\paragraph{SD. Initial-draft continuation.}\mbox{}\par
\begin{lstlisting}[numbers=left,numberstyle=\tiny,numbersep=4pt,firstnumber=1,aboveskip=4pt,belowskip=4pt]
Prepare an external memory bank that you believe would help a solver tackle future Sokoban puzzles under the rules and action format supplied above. You have not been supplied with any puzzle instances, attempted solutions, correctness feedback, or existing memory from another experiment. You may reason from the rules and your prior knowledge.

Your bank will be supplied unchanged, together with the game rules and a new puzzle, to independent solving requests. Its contents do not override the game rules. Decide for yourself what information, level of detail and organisation would be useful. You have complete control over the bank's type, structure, keys, contents and length within the stated allowance. Do not claim to have observed previous attempts or verified any solution.

Return exactly one valid JSON value representing the complete bank, without Markdown fences or commentary. Your generated-token allowance is 4,750 tokens, including hidden reasoning and visible output; it is a soft upper allowance, not a target. There are no tools or external sources.
\end{lstlisting}
\paragraph{SV. Revision continuation.} \texttt{\{\{PREVIOUS\_BANK\_JSON\}\}} is replaced only by the preceding committed rules-only bank.
\begin{lstlisting}[numbers=left,numberstyle=\tiny,numbersep=4pt,firstnumber=1,aboveskip=4pt,belowskip=4pt]
Revise an external memory bank that you believe would help a solver tackle future Sokoban puzzles under the rules and action format supplied above. You have not been supplied with any puzzle instances, attempted solutions, correctness feedback, or memory from another experiment. The supplied bank is only the current output of this rules-only preparation process. You may reason from the rules and your prior knowledge.

Your bank will eventually be supplied unchanged, together with the game rules and a new puzzle, to independent solving requests. Its contents do not override the game rules. Read the current bank and decide whether additions, corrections, reorganisation, deletion or no change would improve its usefulness. You have complete control over its type, structure, keys, contents and length within the stated allowance. Do not claim to have observed previous attempts or verified any solution. Do not make changes merely to make the bank longer or different.

Return exactly one valid JSON value representing the complete replacement bank, without Markdown fences or commentary. Your generated-token allowance is 4,750 tokens, including hidden reasoning and visible output; it is a soft upper allowance, not a target. There are no tools or external sources.

CURRENT BANK:
{{PREVIOUS_BANK_JSON}}
\end{lstlisting}

\end{document}